\documentclass[10pt]{article}
\usepackage{roborookie}

\begin{document}
\thispagestyle{firstpage}

\begin{center}
  {\LARGE\bfseries\color{rrNavy}
    RoboRookie: Benchmarking Embodied Manipulation in\\[3pt]
    Realistic Hidden-State Search Tasks
  }\\[12pt]
  {\normalsize\bfseries
    Kai Ye$^{1,2}$,\quad Songyang Ding$^{1}$,\quad Hongru Zhang$^{1,2}$,\quad Zewei Ye$^{1}$,\quad Chengyang Dong$^{3}$,\\[3pt]
    Kai Wang$^{4}$,\quad Yanzhi Hua$^{5}$,\quad Songyuan Wu$^{2}$,\quad Jihai Xu$^{2}$,\quad Jie Zhao$^{2}$,\quad Bo Zhao$^{1,}$\begingroup\renewcommand\thefootnote{\dag}\footnotemark\endgroup
  }\\[7pt]
  {\small\color{rrSlate}
    $^{1}$School of AI, Shanghai Jiao Tong University\qquad
    $^{2}$Boden AI\qquad
    $^{3}$The University of Hong Kong\\[2pt]
    $^{4}$The Chinese University of Hong Kong, Shenzhen\qquad
    $^{5}$East China University of Science and Technology
  }\\[9pt]
  \raisebox{-0.5\height}{\includegraphics[height=23pt]{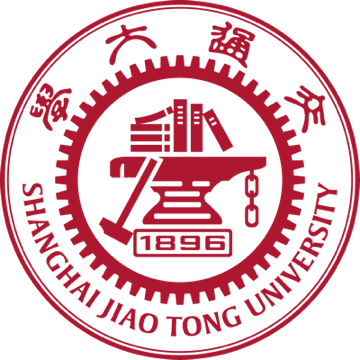}}\hspace{18pt}%
  \raisebox{-0.5\height}{\includegraphics[height=23pt]{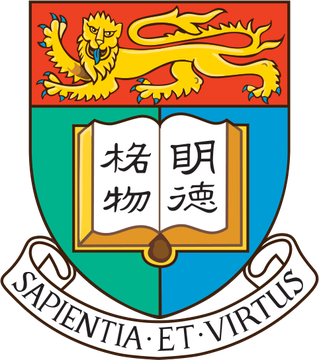}}\hspace{18pt}%
  \raisebox{-0.5\height}{\includegraphics[height=23pt]{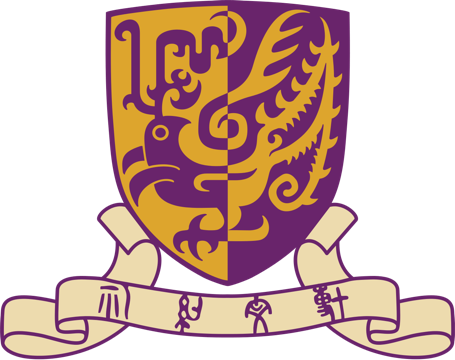}}\hspace{18pt}%
  \raisebox{-0.5\height}{\includegraphics[height=23pt]{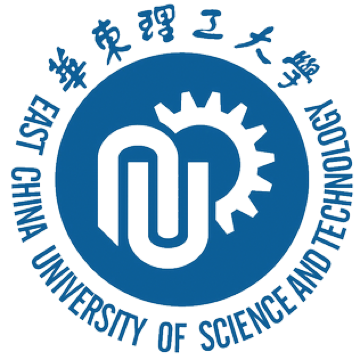}}\hspace{18pt}%
  \raisebox{-0.5\height}{\includegraphics[height=10pt]{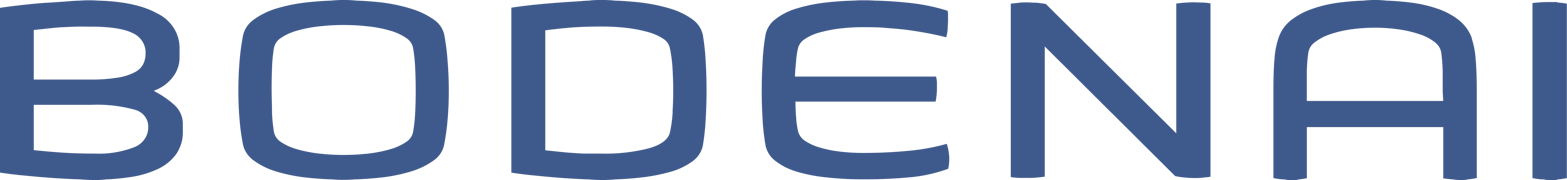}}\\[9pt]
  {\small
    \href{https://github.com/Elvin-yk/RoboRookie}{\raisebox{-0.18em}{\includegraphics[height=1.05em]{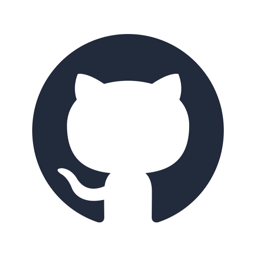}}\,\textbf{Code}}\qquad
    \href{https://huggingface.co/datasets/Elvinky/RoboRookie-Assets}{\raisebox{-0.20em}{\includegraphics[height=1.15em]{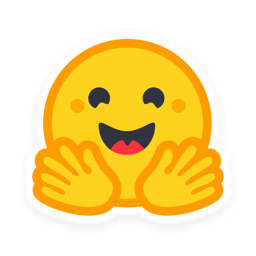}}\,\textbf{Assets}}\qquad
    \href{https://huggingface.co/datasets/Elvinky/roborookie-eval-media}{\raisebox{-0.20em}{\includegraphics[height=1.15em]{figures/icons/icon_hf.png}}\,\textbf{Evaluation Rollouts}}
  }
\end{center}
\begingroup
\renewcommand\thefootnote{\dag}
\footnotetext{Correspondence: Bo Zhao (\texttt{bozhaonanjing@gmail.com}).}
\endgroup

\vspace{4pt}

\begin{tcolorbox}[
  colback=rrLightBg,
  colframe=rrBorder,
  boxrule=0.6pt,
  arc=3pt,
  left=12pt, right=12pt, top=9pt, bottom=9pt
]
\begin{center}
  {\small\bfseries\color{rrNavy} Abstract}
\end{center}
\vspace{-4pt}
\small
Most robotic manipulation benchmarks evaluate short-horizon execution on tidy tabletops where targets are fully visible, target counts are known, and the simulator automatically terminates upon physical success. Real domestic manipulation rarely offers such guarantees: after pulling two soup cans from a box of packing foam, a robot has no external signal telling it whether a third remains buried underneath. We introduce \textbf{RoboRookie}, a photorealistic dual-arm tabletop manipulation benchmark for generalist multimodal agents. It centers on \emph{hidden-state search with unknown target cardinality} ($K \ge 0$, including target-free $K=0$ episodes) and \emph{autonomous stopping}. RoboRookie spans five domestic occlusion scenarios covering articulated containers, everyday clutter, loose packing material, self-occluded surfaces, and tool use. All tasks share a task-agnostic prompt and a unified 6-DoF control interface, requiring agents to autonomously interleave active observation, low-level bimanual manipulation, and episode termination. We evaluate models across three evaluation tracks: vision-only (\textit{RGB}), visible-surface depth projection (\textit{RGB-D}), and ground-truth 3D poses with exact target counts (\textit{Oracle}), disentangling 3D grounding, active verification, and low-level control bottlenecks. Evaluating multiple frontier multimodal models reveals sharp capability cliffs across our benchmark. In \textit{RGB}, half of the models fail on all target-present episodes, while even the most capable models struggle with active underside inspection and sustained tool manipulation. Moreover, confirming target absence under unknown $K$ imposes substantial verification overhead even on successful runs.
\end{tcolorbox}

\section{Introduction}
\label{sec:intro}

Imagine asking a household robot to unpack a cardboard shipping box filled with styrofoam fragments and retrieve every tomato soup can buried inside. After the robot has already dug through the foam and placed two cans onto the mat, it faces a decision: should it stop now, or keep digging in case another can remains hidden? In the physical world, neither the true target count nor an external completion signal is ever given. Premature stopping leaves concealed targets unrecovered, whereas over-cautious checking wastes execution budget without advancing the task. Resolving this uncertainty requires physical interaction: the robot must interleave closed-loop 6-DoF manipulation with active multi-view observation until it has gathered sufficient physical evidence to stop on its own.

\begin{figure}[t]
  \centering
  \includegraphics[width=\textwidth]{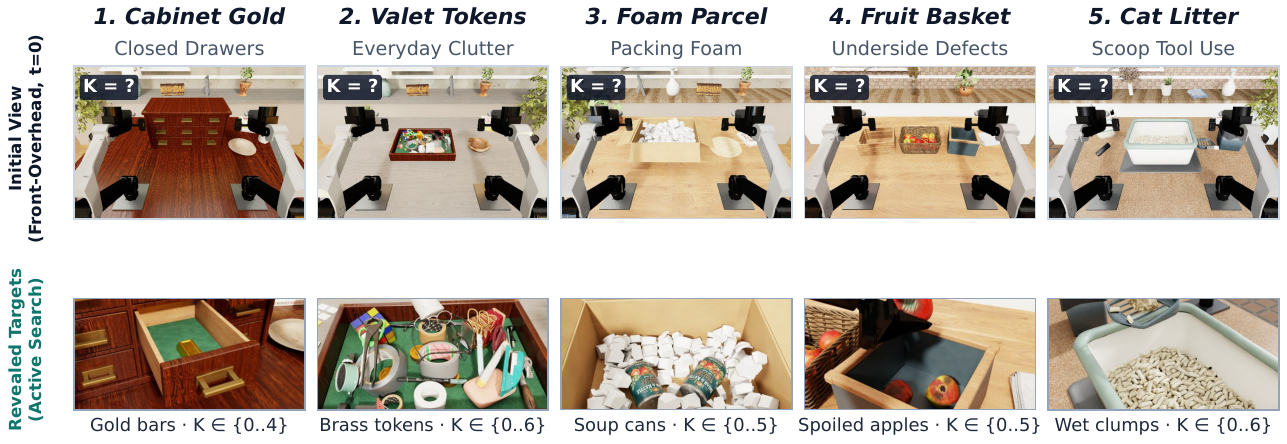}
  \caption{\textbf{The five hidden-state search tasks in RoboRookie.} \emph{Top row:} Initial front-overhead camera views ($t=0$) seen by the dual-arm robot; targets are completely concealed and their count $K \ge 0$ is undisclosed. \emph{Bottom row:} Close-ups of hidden targets revealed through active search across closed drawers (\textit{Cabinet Gold}), tray clutter (\textit{Valet Tokens}), packing foam (\textit{Foam Parcel}), underside fruit defects (\textit{Fruit Basket}), and cat litter requiring a scoop (\textit{Cat Litter}).}
  \label{fig:overview}
\end{figure}

Yet the prevailing evaluation paradigm in robotic manipulation largely bypasses this real-world challenge. Widely adopted simulation suites such as RLBench~\cite{james2020rlbench}, CALVIN~\cite{mees2022calvin}, LIBERO~\cite{liu2023libero}, FurnitureBench~\cite{heo2023furniturebench}, RoboCasa~\cite{nasiriany2024robocasa}, SIMPLER~\cite{li2024simpler}, ManiSkill3~\cite{tao2025maniskill3}, and RoboDojo~\cite{chen2026robodojo} have driven substantial progress in imitation learning and vision-language-action (VLA) policies. Yet these suites predominantly evaluate supervised per-task policies on clean tabletops with fully observable objects, known target counts, and automatic simulator termination. Recent benchmarks for multimodal embodied agents~\cite{yang2025embodiedbench,liu2026roboquest} have begun shifting evaluation toward generalist reasoning and physical exploration, covering emerging paradigms such as hierarchical planner-controller and fast-slow dual-system architectures. Yet two critical gaps remain. First, real-world hidden-state search spans diverse daily-life scenarios (opening drawers, clearing clutter, digging through packing foam, flipping objects to inspect undersides, and sifting cat litter with a tool), whereas existing suites largely focus on clean tabletops. Second, the number of hidden targets $K$ is unknown in practice and may even be zero. Without a known count or simulator auto-termination, an agent must physically verify that no targets remain before stopping, balancing premature stopping against exhaustive search.

To address these gaps, we introduce \textbf{RoboRookie}, a benchmark for evaluating generalist multimodal agents on realistic hidden-state search with unknown target counts and autonomous stopping. Built on dual-arm manipulation in visually realistic daily-life scenes (\autoref{fig:overview}), RoboRookie comprises five tasks: searching drawers (\textit{Cabinet Gold}), clearing tray clutter (\textit{Valet Tokens}), digging through packing foam (\textit{Foam Parcel}), inspecting fruit whose defects face downward (\textit{Fruit Basket}), and sifting cat litter with a scoop (\textit{Cat Litter}). RoboRookie provides no task-specific training splits or high-level motion primitives. Instead, all five tasks share one general prompt and a unified 6-DoF control interface. Agents must decide on their own when to observe, how to move both arms, and when to stop.

Each evaluation mixes target-free ($K=0$) and target-present ($K>0$) scenes without simulator auto-termination, grading physical completion offline once an episode ends (\autoref{fig:protocol}a). Existing benchmarks typically report only a single binary success rate, which cannot distinguish fast, reliable solvers from slow or lucky runs, nor separate genuine search failures from early-stopping bias. RoboRookie therefore evaluates models with multi-dimensional metrics covering execution speed, target-free versus target-present splits, failure decomposition, repeat reliability, post-clear verification overhead, and interaction efficiency. Similarly, vision-only scores alone rarely reveal \emph{why} an embodied agent fails: whether from monocular 3D estimation, incomplete search, or imprecise arm control. To expose these distinct failure modes over the same tasks and tool interface, we evaluate every model across three evaluation tracks (\autoref{fig:protocol}b): vision-only (\textit{RGB}), visible-surface depth projection (\textit{RGB-D}), and ground-truth 3D poses with exact target counts (\textit{Oracle}). Evaluating multiple frontier multimodal models across all three tracks yields four main findings:

\begin{itemize}
  \item \textbf{Sharp capability cliffs.} Half of the evaluated models fail on all target-present episodes in \textit{RGB}, deriving their entire score from target-free scenes, while even capable models struggle to solve tasks reliably across repeated trials.
  \item \textbf{Control limits perception.} Adding depth in \textit{RGB-D} helps only models that already grasp reliably in \textit{RGB}. For models with weak arm control, even ground-truth poses and exact target counts in \textit{Oracle} yield little gain.
  \item \textbf{Inspection and tool gaps.} Top models reliably solve direct-grasp search tasks, yet fail at active underside inspection (\textit{Fruit Basket}) and sustained scoop manipulation (\textit{Cat Litter}), with \textit{Cat Litter} unsolved even in \textit{Oracle}.
  \item \textbf{Verification cost and verbosity.} Verifying absence under unknown $K$ takes 39\%--63\% of time in \textit{RGB} successes; frequent visual checks and concise reasoning outperform verbose chain-of-thought (CoT)~\cite{wei2022chain}.
\end{itemize}

\section{Related Work}
\label{sec:related}

RoboRookie sits at the intersection of three research threads: manipulation simulation benchmarks, interactive perception under occlusion, and evaluation of generalist multimodal embodied agents. \autoref{tab:related} summarizes how RoboRookie compares with prior benchmarks.

\begin{table}[t]
  \centering
  \caption{\textbf{Comparison of RoboRookie with representative robotic manipulation and embodied agent benchmarks.} Symbols: \cmark{} fully supported, \pmark{} partial/subset only, \xmark{} not supported. RoboRookie uniquely combines zero-shot generalist evaluation, cluttered search and tool use, unknown target counts, autonomous stopping without simulator auto-termination, low-level 6-DoF control, and multi-track evaluation.}
  \label{tab:related}
  \footnotesize
  \setlength{\tabcolsep}{4.6pt}
  \resizebox{\textwidth}{!}{%
  \begin{tabular}{@{}lcccccc@{}}
    \toprule
    \textbf{Benchmark} & \textbf{\makecell{Zero-Shot\\Eval}} & \textbf{\makecell{Clutter /\\Tool Search}} & \textbf{\makecell{Unknown\\$K$}} & \textbf{\makecell{Autonomous\\Stopping}} & \textbf{\makecell{Low-Level\\6-DoF Ctrl}} & \textbf{\makecell{Multi-Track\\Eval}} \\
    \midrule
    RLBench~\cite{james2020rlbench}            & \xmark & \xmark & \xmark & \xmark & \cmark & \xmark \\
    CALVIN~\cite{mees2022calvin}               & \xmark & \xmark & \xmark & \xmark & \cmark & \xmark \\
    FurnitureBench~\cite{heo2023furniturebench}& \xmark & \xmark & \xmark & \xmark & \cmark & \pmark \\
    LIBERO~\cite{liu2023libero}                & \xmark & \xmark & \xmark & \xmark & \cmark & \xmark \\
    BEHAVIOR-1K~\cite{li2022behavior1k}        & \xmark & \pmark & \xmark & \xmark & \cmark & \xmark \\
    RoboCasa~\cite{nasiriany2024robocasa}      & \xmark & \xmark & \xmark & \xmark & \cmark & \xmark \\
    The Colosseum~\cite{pumacay2024colosseum}  & \xmark & \xmark & \xmark & \xmark & \cmark & \pmark \\
    SIMPLER~\cite{li2024simpler}               & \cmark & \xmark & \xmark & \xmark & \cmark & \xmark \\
    ManiSkill3~\cite{tao2025maniskill3}        & \xmark & \pmark & \xmark & \xmark & \cmark & \xmark \\
    RoboDojo~\cite{chen2026robodojo}           & \pmark & \pmark & \xmark & \xmark & \cmark & \xmark \\
    EmbodiedBench~\cite{yang2025embodiedbench} & \cmark & \xmark & \xmark & \pmark & \pmark & \pmark \\
    RoboQuest~\cite{liu2026roboquest}          & \cmark & \xmark & \pmark & \cmark & \pmark & \cmark \\
    \midrule
    \textbf{RoboRookie (Ours)}                 & \cmark & \cmark & \cmark & \cmark & \cmark & \cmark \\
    \bottomrule
  \end{tabular}}
\end{table}

\paragraph{Manipulation simulation benchmarks.}
Policy-learning suites such as RLBench~\cite{james2020rlbench}, CALVIN~\cite{mees2022calvin}, LIBERO~\cite{liu2023libero}, FurnitureBench~\cite{heo2023furniturebench}, The Colosseum~\cite{pumacay2024colosseum}, SIMPLER~\cite{li2024simpler}, and ManiSkill3~\cite{tao2025maniskill3} evaluate multi-task skill acquisition, long-horizon chaining, robustness to visual and physical perturbations, and sim-to-real transfer. Large household platforms like BEHAVIOR-1K~\cite{li2022behavior1k} and RoboCasa~\cite{nasiriany2024robocasa} scale scene breadth across hundreds of everyday activities. RoboDojo~\cite{chen2026robodojo} further unifies simulation and real-world evaluation of generalist policies across generalization, memory, precision, long-horizon execution, and open-vocabulary instructions. In nearly all of these suites, however, targets are visible from the start with a fixed, known count. Tasks rarely require active physical search to uncover occluded objects, and episodes end automatically as soon as the simulator detects completion. RoboRookie complements these suites with a focused zero-shot testbed for hidden-state search and autonomous stopping.

\paragraph{Interactive perception under occlusion.}
Interactive perception~\cite{bohg2017interactive} established that physical interaction unlocks sensory information inaccessible to passive vision. Mechanical Search~\cite{danielczuk2019mechanical} formalized multi-step retrieval of a single known target buried beneath bin clutter using specialized push, suction, and grasp policies. Pajarinen et al.~\cite{pajarinen2023pomdp} formulated POMDP manipulation planning under unknown object composition, including retrieving an unknown number of targets from clutter. RoboRookie brings these challenges into photorealistic 6-DoF bimanual simulation for generalist zero-shot multimodal agents. It expands beyond bin clutter to five everyday scenarios (drawers, tray clutter, packing foam, fruit inspection, and litter scooping) and explicitly includes target-free episodes.

\paragraph{Generalist multimodal embodied agent benchmarks.}
EmbodiedBench~\cite{yang2025embodiedbench} evaluates multimodal LLMs across high-level planning and low-level manipulation suites, highlighting severe spatial grounding deficits. Most closely related to our work, RoboQuest~\cite{liu2026roboquest} pioneers goal-directed physical exploration (search, inspection, and interactive testing) with autonomous stopping, showing that frontier vision-language models (VLMs) stop prematurely even when isolated execution skills succeed. RoboRookie complements this line of work along three axes. First, it enforces unknown target counts $K \ge 0$ including target-free scenes, enabling direct measurement of verification overhead and target-free stopping. Second, it tests multi-step search across cluttered and occluded scenes (including tool use and underside inspection) using only low-level 6-DoF actions. Third, it evaluates models across three tracks (\textit{RGB}, \textit{RGB-D}, and \textit{Oracle}) to separate 3D grounding, active verification, and low-level control bottlenecks.

\section{RoboRookie Benchmark}
\label{sec:benchmark}

In this section, we first formalize the problem (\secref{sec:formulation}) and then introduce the five tasks in RoboRookie (\secref{sec:tasks}).

\subsection{Problem Formulation}
\label{sec:formulation}

Each episode instantiates a realistic manipulation environment equipped with a fixed dual-arm robot and an unknown number of hidden target objects $K \in \{0, 1, \dots, K_{\max}\}$. At $t=0$, all targets are concealed from the agent's initial view, and the agent receives only a natural-language task instruction. At each decision step, the agent selects an action $a \in \mathcal{A}^{\text{obs}} \cup \mathcal{A}^{\text{ctrl}} \cup \{a^{\text{stop}}\}$ from three modalities:

\paragraph{Active observation ($a \in \mathcal{A}^{\text{obs}}$).}
The agent queries live RGB frames from a chosen subset of the onboard cameras (a fixed front-overhead camera plus left and right wrist cameras) along with dual-arm proprioception, without advancing simulation time ($\Delta T_{\text{sim}} = 0$).

\paragraph{Low-level physical control ($a \in \mathcal{A}^{\text{ctrl}}$).}
The agent drives one or both arms in 6-DoF Cartesian end-effector space or 14-DoF joint space over a commanded motion duration $\Delta t \in [0.15, 3.0]$\,s, advancing physical simulation.

\paragraph{Autonomous stopping ($a = a^{\text{stop}}$).}
The agent explicitly terminates the episode and submits the resulting physical world state to offline verification.

Because the simulator never auto-terminates upon completion and never reveals remaining target counts, episode success requires satisfying two conditions jointly: \emph{physical clearance} and \emph{autonomous stopping}. Physical clearance holds when all $K$ hidden targets rest stably in the designated delivery zone without violating task rules. Autonomous stopping holds when the agent explicitly invokes $a^{\text{stop}}$ to terminate the episode. In target-free episodes ($K=0$), physical clearance already holds at $t=0$, yet the agent must still inspect the scene to verify that no targets are hidden before stopping.

\subsection{Benchmark Tasks}
\label{sec:tasks}

Rather than designing clean, lab-style pick-and-place tasks where everything is visible from the outset, RoboRookie focuses on \textbf{five realistic everyday tasks} that capture common real-world difficulties: targets cannot be seen at a glance, are concealed in distinct ways, and come with no external signal indicating when the task is complete (\autoref{fig:overview}, \autoref{tab:tasks}). Detailed task settings and reproducible configurations appear in \appref{app:prompts}.

\begin{table}[t]
  \centering
  \caption{\textbf{Overview of the five RoboRookie tasks.} Exact per-seed settings and object counts appear in \appref{app:seeds}.}
  \label{tab:tasks}
  \footnotesize
  \setlength{\tabcolsep}{5.0pt}
  \begin{tabular}{@{}lccccc@{}}
    \toprule
    \textbf{Task} & \textbf{How Targets Are Hidden} & \textbf{\makecell{Hidden Targets\\(Official $K$)}} & \textbf{Scene Setup} & \textbf{Delivery Zone} & \textbf{Special Rule} \\
    \midrule
    \textit{Cabinet Gold} & Closed drawers & \makecell{Gold bars\\$K \in \{0,2,3,4\}$} & 9 wooden drawers & Round wooden tray & None \\
    \addlinespace[2pt]
    \textit{Valet Tokens} & Buried under clutter & \makecell{Brass tokens\\$K \in \{0,3,5,6\}$} & Everyday tray clutter & Carved wooden bowl & None \\
    \addlinespace[2pt]
    \textit{Foam Parcel}  & Buried in packing foam & \makecell{Soup cans\\$K \in \{0,2,3,5\}$} & Cardboard box + foam & Woven placemat & \makecell{Spill logged\\only} \\
    \addlinespace[2pt]
    \textit{Fruit Basket} & Downward-facing defects & \makecell{Spoiled apples\\$K \in \{0,2,4,5\}$} & Basket + transfer crate & Waste bin & \makecell{\textbf{0 false}\\discards} \\
    \addlinespace[2pt]
    \textit{Cat Litter}   & Buried in cat litter & \makecell{Wet clumps\\$K \in \{0,3,5,6\}$} & Litter box + scoop & Lined waste bin & \makecell{\textbf{Scoop only}\\(no bare hand)} \\
    \bottomrule
  \end{tabular}
\end{table}

\begin{itemize}
  \item \textbf{\textit{Cabinet Gold}.} A $3 \times 3$ wooden drawer cabinet sits on a desk, with $K \in [0, 4]$ gold bars hidden inside different drawers. To ensure no gold bars are missed, the robot must open and check all nine drawers and place every gold bar it finds onto the wooden tray on the right.
  \item \textbf{\textit{Valet Tokens}.} A valet tray on the table is packed with everyday clutter (scissors, pens, tape, tools, and small cases) covering $K \in [0, 6]$ brass tokens at the bottom. The robot must clear the clutter aside to uncover the tray floor and place every token it finds into the wooden bowl.
  \item \textbf{\textit{Foam Parcel}.} An open cardboard shipping box is filled with packing foam burying $K \in [0, 5]$ tomato soup cans. Digging through the foam causes nearby pieces to shift and fall back in, so the robot must excavate down to the box floor and place every soup can onto the placemat.
  \item \textbf{\textit{Fruit Basket}.} A fruit basket in the center holds apples, with an empty wooden crate on the left and a waste bin on the right. Among the healthy apples, $K \in [0, 5]$ are spoiled with rot, mold, shriveling, or splits, and every spoiled apple has its damaged side facing downward. Looking from above is insufficient: the robot must pick up and flip apples to inspect their undersides, move healthy apples to the crate as needed, discard every spoiled apple into the waste bin, and avoid discarding healthy apples.
  \item \textbf{\textit{Cat Litter}.} A litter box filled with tofu cat litter buries $K \in [0, 6]$ wet clumps beneath the surface, with a slotted scoop resting beside the box. The robot must not touch, grasp, or poke clumps with its bare gripper. Instead, it must pick up the scoop, dig through the litter, lift and sift each clump over the rim, and dump it into the waste bin.
\end{itemize}

\section{Evaluation}
\label{sec:protocol}

\subsection{Agent Interface}
\label{sec:agent_first}

RoboRookie evaluates agents zero-shot: no training or development split is provided, and all five tasks share one task-agnostic system prompt and control interface (\appref{app:prompts}). Whenever an agent requests an observation, it receives live RGB views from the overhead and wrist cameras together with dual-arm proprioception, allowing it to choose how often to look and when to chain motions. Physical control is restricted to low-level 6-DoF end-effector poses or 14-DoF joint commands, with no high-level manipulation primitives. To prevent runaway episodes without leaking step budgets to the agent, the evaluation harness enforces undisclosed server-side execution limits (simulation time and turn limits; full details in \appref{app:physics}).

\begin{figure}[t]
  \centering
  \includegraphics[width=\textwidth]{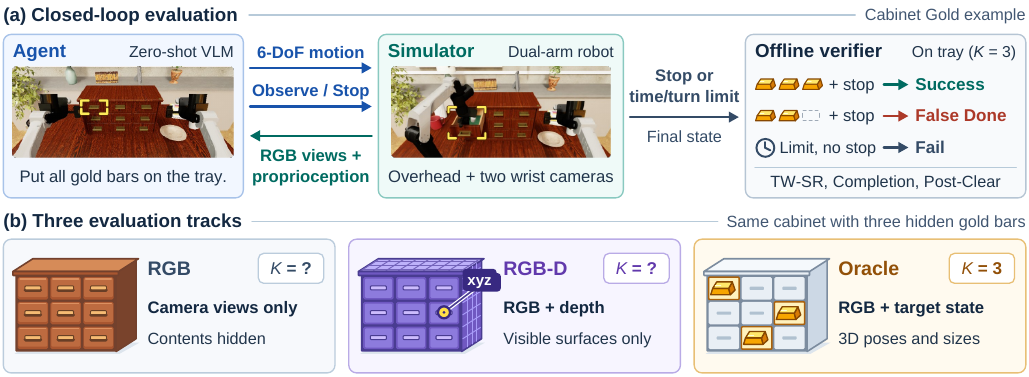}
  \caption{\textbf{Closed-loop evaluation architecture and three evaluation tracks.} \emph{(a)} The agent interacts with the simulator through low-level 6-DoF control, active observation, and autonomous stop actions; an offline verifier scores the final physical state. \emph{(b)} Three evaluation tracks (\textit{RGB}, \textit{RGB-D}, and \textit{Oracle}) share the same tasks, seeds, low-level control interface, and offline verifier while varying the available perception and state information.}
  \label{fig:protocol}
\end{figure}

\subsection{Evaluation Tracks}
\label{sec:tracks}

When an agent fails in vision-only evaluation, the failure can arise from monocular 3D spatial estimation, incomplete physical search and stopping under unknown $K$, or low-level 6-DoF manipulation control. To disentangle these factors, we evaluate every model across three evaluation tracks that share the exact same tasks, seeds, low-level arm control interface, and offline verifier (\autoref{fig:protocol}b):

\paragraph{\textit{RGB} (main benchmark track).}
This track relies solely on three-camera RGB observations with an unknown target count $K \ge 0$.

\paragraph{\textit{RGB-D}.}
This track adds rendered camera depth to \textit{RGB}, projecting queried pixels of \emph{visible surfaces} into 3D world points. It provides no ground-truth object poses, cannot see occluded objects, and keeps $K \ge 0$ unknown, isolating monocular 2D-to-3D grounding error.

\paragraph{\textit{Oracle}.}
This track discloses the exact target count $K$ in the task instruction and lets the agent query live simulator ground-truth 3D poses and sizes of all targets (including occluded ones) and key scene containers (without the depth-projection tool). By bypassing perception uncertainty, hidden-state discovery, and unknown-$K$ stopping, \textit{Oracle} isolates low-level 6-DoF manipulation and tool-control bottlenecks.

\subsection{Evaluation Matrix}
\label{sec:matrix}

Every model--track evaluation executes \textbf{5 tasks $\times$ 4 fixed seeds $\times$ 3 independent repeats = 60 episodes}. Each task's four seeds consist of one target-free episode ($K=0$, 15/60 = 25\%) and three target-present episodes ($K \in \{2,3,4,5,6\}$, 45/60 = 75\%; exact seed table in \appref{app:seeds}).

\subsection{Evaluation Metrics}
\label{sec:metrics}

Once an episode ends, an offline verifier checks the final physical state directly in the simulator; a target counts as completed when it rests stably inside its delivery zone. Because a single binary success rate conflates distinct failure modes, hides early-stopping shortcuts on empty scenes, and overlooks speed, consistency, and verification cost, we organize evaluation into four motivation-driven metric groups:

\paragraph{Outcome decomposition (SR, FD, and Fail).}
Binary success alone cannot tell whether a failing agent stopped prematurely out of overconfidence (or broke a task rule) versus stalled until exhausting its budget. Every episode therefore resolves to one of three mutually exclusive outcomes ($\text{SR} + \text{FD} + \text{Fail} = 100\%$): \textbf{Success Rate (SR)} requires clearing all $K$ targets without rule violations and explicitly calling stop; \textbf{False Done (FD)} occurs when the agent calls stop while targets remain unrecovered or after violating a task rule (such as bare-hand clump contact in \textit{Cat Litter} or discarding a healthy apple in \textit{Fruit Basket}); and \textbf{Fail} occurs when the episode hits the simulation time or turn limit before stopping, regardless of partial progress or physical clearance.

\paragraph{Target-presence split and partial progress (TP-SR, Completion Rate, and Target-Free Stop).}
Because $25\%$ of official episodes are target-free ($K=0$) and already physically clear at $t=0$, a model that simply stops early without searching can accumulate deceptive overall SR. Conversely, full-episode SR gives zero credit to an agent that retrieves most hidden targets before missing the last one. We therefore report target-present ($K>0$) and target-free ($K=0$) splits separately: \textbf{Target-Present SR (TP-SR)} measures full-episode success on $K>0$, \textbf{Completion Rate} measures the mean fraction of targets recovered ($\text{completed}/K$), and \textbf{Target-Free Stop} measures the fraction of $K=0$ episodes where the agent terminates correctly without timing out or violating rules.

\paragraph{Repeat reliability (Pass\textsuperscript{3} and Pass@3).}
Mean success across stochastic rollouts cannot distinguish a model that solves a scene dependably from one that succeeds occasionally by luck. Following~\cite{yao2025taubench,chen2021evaluating}, we aggregate across three repeats per target-present seed: \textbf{Pass@3} measures the fraction solved on at least one repeat (capability ceiling), whereas \textbf{Pass\textsuperscript{3}} measures the fraction solved on all three (deployment reliability).

\paragraph{Speed, verification overhead, and efficiency (TW-SR, PC, and Interaction/Tokens).}
Under unknown $K$ without auto-termination, two agents with identical SR can behave very differently in practice: one clears targets and stops decisively, whereas another spends minutes re-checking an already empty scene or burns huge reasoning budgets on open-loop plans. \textbf{Time-Weighted Success Rate (TW-SR)} rewards faster, decisive completions by discounting each successful episode by its total simulated execution time $T_{\text{sim}}$ (in seconds):
\begin{equation}
  \text{TW-SR} \;=\; \frac{\mathbb{I}[\text{Success}]}{1 + T_{\text{sim}} / 60}.
  \label{eq:twsr}
\end{equation}
\textbf{Post-Clear Time (PC)} isolates the simulation time elapsed \emph{after} all targets are physically cleared until termination, quantifying the overhead of confirming absence. Finally, for \textbf{interaction and compute efficiency}, we record per-episode observation and control calls, prompt tokens (with KV cache hit rate), output tokens, and peak context length.

\section{Experiments}
\label{sec:experiments}

We evaluate multiple frontier multimodal models across all three tracks, examining main \textit{RGB} results (\secref{sec:rq1}), comparisons across the \textit{RGB-D} and \textit{Oracle} tracks (\secref{sec:rq2}), per-task breakdowns (\secref{sec:rq3}), and verification cost, stopping, and efficiency (\secref{sec:rq4}); detailed qualitative failure analysis and trajectory logs appear in \appref{app:perseed}.

\subsection{Experimental Setup}
\label{sec:setup}

We evaluate six frontier multimodal models spanning four model families: \textbf{GPT-6.3 Astra}~\cite{openai2026gpt63astra}, \textbf{GPT-6.2 Astra}~\cite{openai2026gpt62astra}, \textbf{Gemini~4 Neon}~\cite{deepmind2026gemini4neon}, \textbf{DeepSeek-V4.1-Flash}~\cite{deepseek2026v41flash}, \textbf{Qwen4-Max}~\cite{qwen2026qwen4max}, and \textbf{Qwen4-35B-A3B}~\cite{qwen2026qwen435b}. All six models are evaluated across all three tracks.

All models use end-effector pose control with full multimodal conversation history retained (no image pruning), native multi-turn reasoning enabled, and identical system prompts and tool definitions across tasks. Full deployment and runtime configurations appear in \appref{app:deployment}.

\subsection{Main Results}
\label{sec:rq1}

\begin{table}[t]
  \centering
  \caption{\textbf{Main results on the \textit{RGB} track.} Abbreviations: SR = Success Rate, TW-SR = Time-Weighted Success Rate, FD = False Done, TP-SR = Target-Present SR ($K>0$). Separating target-free ($K=0$) from target-present ($K>0$) episodes reveals that half of the models fail completely whenever hidden targets exist.}
  \label{tab:rq1_main}
  \footnotesize
  \setlength{\tabcolsep}{3.4pt}
  \resizebox{\textwidth}{!}{%
  \begin{tabular}{@{}clccccccccccc@{}}
    \toprule
    \multirow{2}{*}{\textbf{\#}} & \multirow{2}{*}{\textbf{Model}} & \multicolumn{4}{c}{\textbf{Overall (60 eps)}} & \textbf{Target-Free (15)} & \multicolumn{6}{c}{\textbf{Target-Present (45 eps)}} \\
    \cmidrule(lr){3-6} \cmidrule(lr){7-7} \cmidrule(lr){8-13}
     & & \textbf{SR} & \textbf{TW-SR} & \textbf{FD} & \textbf{Fail} & \textbf{\makecell{Target-Free\\Stop}} & \textbf{TP-SR} & \textbf{\makecell{Completion\\Rate}} & \textbf{FD} & \textbf{Fail} & \textbf{Pass\textsuperscript{3}} & \textbf{Pass@3} \\
    \midrule
    1 & \textbf{GPT-6.3 Astra}       & \textbf{68.3\%} & \textbf{0.222} & \textbf{15.0\%} & \textbf{16.7\%} & 93.3\%          & \textbf{60.0\%} & \textbf{67.5\%} & \textbf{20.0\%} & \textbf{20.0\%} & \textbf{60.0\%} & \textbf{60.0\%} \\
    2 & \textbf{GPT-6.2 Astra}       & 51.7\%          & 0.165          & 18.3\%          & 30.0\%          & 60.0\%          & 48.9\%          & 61.3\%          & 22.2\%          & 28.9\%          & 26.7\%          & \textbf{60.0\%} \\
    3 & \textbf{Gemini 4 Neon}       & 38.3\%          & 0.105          & 28.3\%          & 33.3\%          & \textbf{100.0\%}& 17.8\%          & 46.0\%          & 37.8\%          & 44.4\%          & 0.0\%           & 40.0\% \\
    4 & \textbf{DeepSeek-V4.1-Flash} & 21.7\%          & 0.067          & 60.0\%          & 18.3\%          & 86.7\%          & 0.0\%           & 1.2\%           & 80.0\%          & \textbf{20.0\%} & 0.0\%           & 0.0\% \\
    5 & \textbf{Qwen4-Max}           & 16.7\%          & 0.039          & 23.3\%          & 60.0\%          & 66.7\%          & 0.0\%           & 0.4\%           & 31.1\%          & 68.9\%          & 0.0\%           & 0.0\% \\
    6 & \textbf{Qwen4-35B-A3B}       & 3.3\%           & 0.007          & 20.0\%          & 76.7\%          & 13.3\%          & 0.0\%           & 2.0\%           & 26.7\%          & 73.3\%          & 0.0\%           & 0.0\% \\
    \bottomrule
  \end{tabular}}
\end{table}

\begin{figure}[t]
  \centering
  \includegraphics[width=\textwidth]{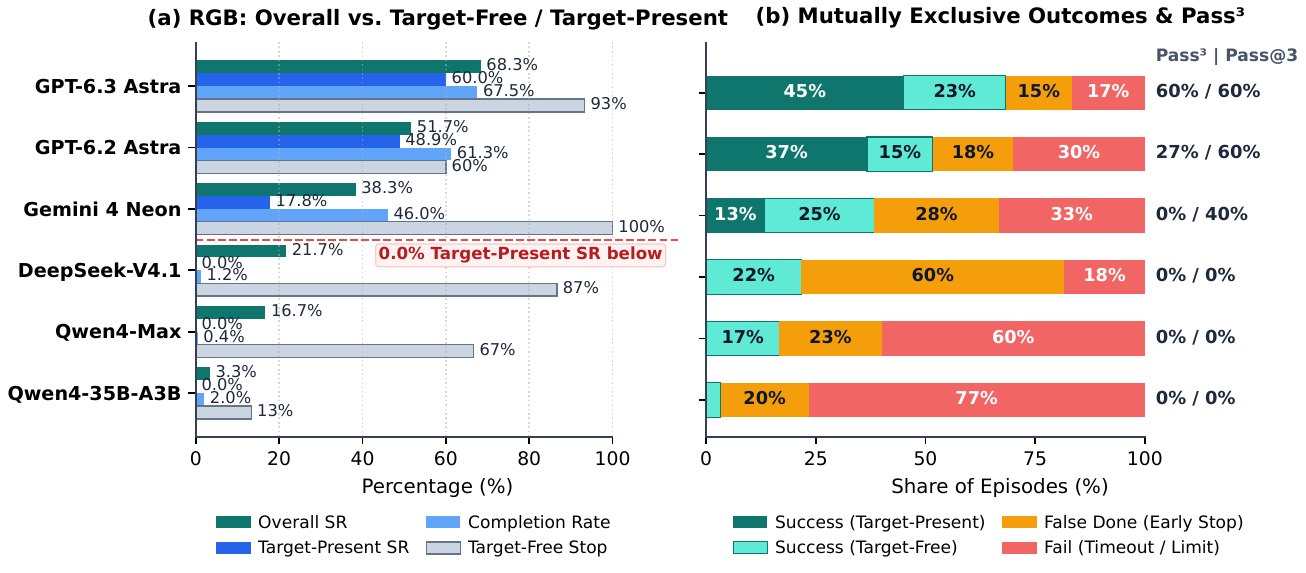}
  \caption{\textbf{Main \textit{RGB} results and outcome breakdown.} \emph{(a)} Overall, target-free, and target-present performance across models; \emph{(b)} mutually exclusive outcomes with target-present Pass\textsuperscript{3} and Pass@3 listed on the right. Only the top three models solve target-present episodes, and repeat consistency varies sharply even among capable models.}
  \label{fig:rq1}
\end{figure}

\autoref{tab:rq1_main} and \autoref{fig:rq1} summarize main \textit{RGB} performance across all four metric groups from \secref{sec:metrics}, directly answering what overall SR alone obscures:

\paragraph{Outcome decomposition: premature stopping vs.\ budget exhaustion (SR, FD, and Fail).}
Even across five tasks, RoboRookie cleanly separates frontier models, with overall SR spanning \textbf{65.0 percentage points} ($3.3\%$ to $68.3\%$). Decomposing failures into FD and Fail directly exposes opposite error behaviors hidden by overall SR. DeepSeek-V4.1-Flash exhibits an aggressive early-stopping bias, committing \textbf{80.0\% FD} (vs.\ $20.0\%$ Fail) on target-present scenes; its seemingly high $86.7\%$ Target-Free Stop is thus a byproduct of stopping early rather than verified search. Conversely, Qwen4-Max ($68.9\%$ Fail on target-present scenes) and Qwen4-35B-A3B ($73.3\%$ Fail and only $13.3\%$ Target-Free Stop) rarely stop prematurely and instead stall until hitting execution limits. Top models suppress both failure types simultaneously, with GPT-6.3 Astra achieving the lowest overall FD ($15.0\%$) and Fail ($16.7\%$) while raising Target-Free Stop from $60.0\%$ (GPT-6.2 Astra) to $93.3\%$.

\paragraph{Target-presence split and partial progress (TP-SR, Completion Rate, and Target-Free Stop).}
Separating target-free ($K=0$) from target-present ($K>0$) episodes confirms why overall SR alone overstates weak models. DeepSeek-V4.1-Flash ($21.7\%$ overall SR), Qwen4-Max ($16.7\%$), and Qwen4-35B-A3B ($3.3\%$) all score \textbf{0.0\% TP-SR (0/45)} and recover only $0.4\%$--$2.0\%$ of hidden targets, meaning their entire \textit{RGB} score comes from target-free scenes. At the same time, Completion Rate addresses our partial-progress motivation by separating active searchers from non-starters: Gemini~4 Neon recovers $46.0\%$ of hidden targets (far above the bottom three models), yet drops to $17.8\%$ TP-SR because missing even a single remaining target prevents full-episode success.

\paragraph{Repeat reliability (Pass\textsuperscript{3} vs.\ Pass@3).}
Aggregating three independent repeats per seed separates occasional lucky runs from dependable execution. GPT-6.2 Astra reaches $60.0\%$ Pass@3 on target-present seeds (matching GPT-6.3 Astra's ceiling) yet falls to $26.7\%$ Pass\textsuperscript{3} (a $33.3$\,pp reliability gap), while Gemini~4 Neon reaches $40.0\%$ Pass@3 without solving a single seed on all three repeats ($0.0\%$ Pass\textsuperscript{3}). By contrast, GPT-6.3 Astra closes this gap completely (\textbf{60.0\% Pass\textsuperscript{3} = 60.0\% Pass@3}), demonstrating consistent execution across every solvable seed.

\paragraph{Speed, verification overhead, and efficiency (TW-SR, PC, and Interaction/Tokens).}
Time- and resource-aware metrics expose wide efficiency differences even among models that solve the same tasks. Across models, TW-SR spans \textbf{over $30\times$} ($0.007$ to $0.222$), amplifying the lead of decisive solvers: GPT-6.3 Astra leads GPT-6.2 Astra by $+16.6$\,pp in SR ($51.7\% \to 68.3\%$) but $+34.5\%$ in TW-SR ($0.165 \to 0.222$), while Gemini~4 Neon's TW-SR ($0.105$) is under half of GPT-6.3 Astra's despite achieving over half its SR ($38.3\%$). Post-Clear Time explains why: even on successful \textit{RGB} episodes, GPT-6.3 Astra, GPT-6.2 Astra, and Gemini~4 Neon spend $42.8\%$ ($63.3$\,s), $38.8\%$ ($56.9$\,s), and $63.0\%$ ($115.7$\,s) of total simulation time confirming absence after all targets are cleared (\autoref{tab:rq4_tax}). Finally, interaction and compute metrics show that higher accuracy comes from tight visual feedback rather than verbose deliberation: GPT-6.3 Astra averages $1.95$ actions per observation and $10.5$\,k output tokens per episode, whereas the bottom three models generate $11$--$21\times$ more output tokens ($118.5$--$225.3$\,k) while failing every target-present run (\secref{sec:rq4}, \appref{app:failure_modes}).

\subsection{Evaluation Tracks: RGB-D and Oracle}
\label{sec:rq2}

\begin{table}[t]
  \centering
  \caption{\textbf{Performance comparison across the three evaluation tracks.} Abbreviations: SR = Success Rate, TP-SR = Target-Present SR ($K>0$), TW-SR = Time-Weighted Success Rate.}
  \label{tab:rq2_tracks}
  \footnotesize
  \setlength{\tabcolsep}{3.0pt}
  \resizebox{\textwidth}{!}{%
  \begin{tabular}{@{}lcccccccccccc@{}}
    \toprule
    \multirow{2}{*}{\textbf{Model}} & \multicolumn{4}{c}{\textbf{\textit{RGB}}} & \multicolumn{4}{c}{\textbf{\textit{RGB-D}}} & \multicolumn{4}{c}{\textbf{\textit{Oracle}}} \\
    \cmidrule(lr){2-5} \cmidrule(lr){6-9} \cmidrule(lr){10-13}
     & \textbf{SR} & \textbf{TP-SR} & \textbf{\makecell{Completion\\Rate}} & \textbf{TW-SR} & \textbf{SR} & \textbf{TP-SR} & \textbf{\makecell{Completion\\Rate}} & \textbf{TW-SR} & \textbf{SR} & \textbf{TP-SR} & \textbf{\makecell{Completion\\Rate}} & \textbf{TW-SR} \\
    \midrule
    \textbf{GPT-6.3 Astra}       & \textbf{68.3\%} & \textbf{60.0\%} & \textbf{67.5\%} & \textbf{0.222} & \textbf{68.3\%} & \textbf{57.8\%} & \textbf{65.7\%} & \textbf{0.236} & 80.0\% & 73.3\% & \textbf{87.3\%} & 0.496 \\
    \textbf{GPT-6.2 Astra}       & 51.7\% & 48.9\% & 61.3\% & 0.165 & 60.0\% & 55.6\% & 63.4\% & 0.201 & \textbf{85.0\%} & \textbf{80.0\%} & 81.2\% & \textbf{0.514} \\
    \textbf{Gemini 4 Neon}       & 38.3\% & 17.8\% & 46.0\% & 0.105 & 56.7\% & 42.2\% & 57.0\% & 0.166 & 75.0\% & 66.7\% & 76.7\% & 0.430 \\
    \textbf{DeepSeek-V4.1-Flash} & 21.7\% &  0.0\% &  1.2\% & 0.067 & 20.0\% &  0.0\% &  6.1\% & 0.068 & 30.0\% &  6.7\% & 20.6\% & 0.244 \\
    \textbf{Qwen4-Max}           & 16.7\% &  0.0\% &  0.4\% & 0.039 & 20.0\% &  0.0\% &  9.0\% & 0.046 & 33.3\% & 11.1\% & 18.6\% & 0.230 \\
    \textbf{Qwen4-35B-A3B}       &  3.3\% &  0.0\% &  2.0\% & 0.007 & 23.3\% &  2.2\% &  5.7\% & 0.077 & 28.3\% &  4.4\% & 22.2\% & 0.255 \\
    \bottomrule
  \end{tabular}}
\end{table}

\begin{figure}[t]
  \centering
  \includegraphics[width=\textwidth]{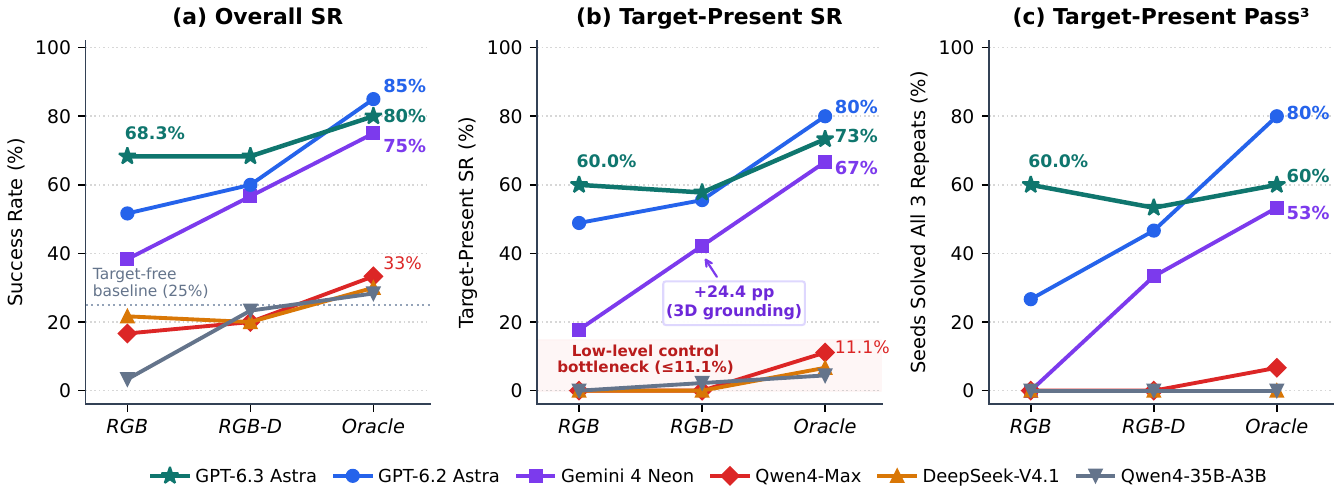}
  \caption{\textbf{Performance across the three evaluation tracks.} Overall SR \emph{(a)}, Target-Present SR \emph{(b)}, and Target-Present Pass\textsuperscript{3} \emph{(c)} across \textit{RGB}, \textit{RGB-D}, and \textit{Oracle}. Depth assistance in \textit{RGB-D} mainly benefits models with viable manipulation in \textit{RGB}, whereas weaker models remain bottlenecked by low-level control even under \textit{Oracle}.}
  \label{fig:rq2}
\end{figure}

Comparing \textit{RGB} against \textit{RGB-D} and \textit{Oracle} (\autoref{tab:rq2_tracks}, \autoref{fig:rq2}) isolates three distinct bottlenecks:

\paragraph{Visible-surface depth assistance (\textit{RGB} vs.\ \textit{RGB-D}).}
Adding visible-surface pixel-to-3D projection acts as a force multiplier only for models that already execute reliable closed-loop grasps in \textit{RGB}. Gemini~4 Neon gains \textbf{$+18.4$\,pp overall} ($38.3\% \to 56.7\%$) and \textbf{$+24.4$\,pp in TP-SR} ($17.8\% \to 42.2\%$), raising Pass\textsuperscript{3} from $0.0\%$ to $33.3\%$ (\autoref{fig:rq2}c). GPT-6.2 Astra improves by $+8.3$\,pp overall ($51.7\% \to 60.0\%$) and nearly doubles Pass\textsuperscript{3} ($26.7\% \to 46.7\%$). GPT-6.3 Astra remains the top model in \textit{RGB-D} ($68.3\%$ SR, $57.8\%$ TP-SR, $0.236$ TW-SR). Because it already solves $100\%$ of the three direct-grasp target-present tasks in \textit{RGB}, depth projection mainly removes its single target-free timeout (Target-Free Stop $93.3\% \to 100.0\%$) and speeds up execution ($T_{\text{sim}}$ drops from $155.8$\,s to $129.0$\,s). Static depth still cannot resolve underside inspection or tool control. By contrast, DeepSeek-V4.1-Flash ($0.0\%$ TP-SR), Qwen4-Max ($0.0\%$), and Qwen4-35B-A3B ($2.2\%$; its $+20.0$\,pp overall rise stems almost entirely from Target-Free Stop jumping from $13.3\%$ to $86.7\%$) gain little in Completion Rate ($1\%$--$2\% \to 6\%$--$9\%$).

\paragraph{Bypassing perception and search (\textit{RGB} vs.\ \textit{Oracle}).}
Providing exact target counts $K$ and live ground-truth 3D poses in \textit{Oracle} yields large gains for all three stronger models. GPT-6.2 Astra improves by $+33.3$\,pp over \textit{RGB} ($51.7\% \to 85.0\%$, TP-SR $48.9\% \to 80.0\%$, FD $18.3\% \to 0.0\%$), and Gemini~4 Neon gains $+36.7$\,pp ($38.3\% \to 75.0\%$, TP-SR $17.8\% \to 66.7\%$). GPT-6.3 Astra gains $+11.7$\,pp overall ($68.3\% \to 80.0\%$, TP-SR $60.0\% \to 73.3\%$, FD $15.0\% \to 3.3\%$) and achieves the highest Completion Rate of any run (\textbf{87.3\%}, driven by $44.8\%$ completion on \textit{Cat Litter}). Its overall SR trails GPT-6.2 Astra slightly due to three isolated placement or deadlock misses on \textit{Valet Tokens} and \textit{Foam Parcel}. Comparing \textit{RGB-D} and \textit{Oracle} shows a further $11.7$--$25.0$\,pp gap for the top three models, reflecting the cost of hidden-state discovery and unknown-$K$ stopping (especially on \textit{Fruit Basket}, \secref{sec:rq3}).

\paragraph{Low-level manipulation bottleneck.}
Even in \textit{Oracle}, where exact target counts $K$ and live 3D poses of every object, container, and drawer are directly available, weaker models still fail heavily. Qwen4-Max ($11.1\%$ TP-SR, $18.6\%$ completion), DeepSeek-V4.1-Flash ($6.7\%$, $20.6\%$), and Qwen4-35B-A3B ($4.4\%$, $22.2\%$) remain $>55$--$65$\,pp below the three stronger models ($66.7\%$--$80.0\%$ TP-SR). Knowing \emph{what} and \emph{where} every hidden target is cannot compensate for failures in 6-DoF gripper orientation, pre-grasp clearance, drawer pulling, and collision-free motion sequencing.

\subsection{Per-Task Analysis}
\label{sec:rq3}

\begin{table}[t]
  \centering
  \caption{\textbf{Per-task success rates across evaluation tracks.} Each cell reports Overall / Target-Present SR (\%). Direct-grasp search tasks are largely solved by top models, \textit{Fruit Basket} succeeds reliably only under \textit{Oracle}, and target-present \textit{Cat Litter} remains unsolved across all tracks.}
  \label{tab:rq3_pertask}
  \footnotesize
  \setlength{\tabcolsep}{3.8pt}
  \begin{tabular}{@{}llccccc@{}}
    \toprule
    \textbf{Track} & \textbf{Model} & \textbf{\textit{Cabinet Gold}} & \textbf{\textit{Valet Tokens}} & \textbf{\textit{Foam Parcel}} & \textbf{\textit{Fruit Basket}} & \textbf{\textit{Cat Litter}} \\
    \midrule
    \multirow{6}{*}{\textit{RGB}}
      & GPT-6.3 Astra       & \textbf{100.0 / 100.0} & \textbf{100.0 / 100.0} & \textbf{91.7 / 100.0} & 25.0 / \textcolor{rrRed}{0.0} & 25.0 / \textcolor{rrRed}{0.0} \\
      & GPT-6.2 Astra       & 75.0 / 66.7 & 91.7 / 100.0 & 75.0 / 77.8 & 16.7 / \textcolor{rrRed}{0.0} & 0.0 / \textcolor{rrRed}{0.0} \\
      & Gemini 4 Neon       & 33.3 / 11.1 & 41.7 / 22.2 & 66.7 / 55.6 & 25.0 / \textcolor{rrRed}{0.0} & 25.0 / \textcolor{rrRed}{0.0} \\
      & DeepSeek-V4.1-Flash & 16.7 /  0.0 & 25.0 /  0.0 & 16.7 /  0.0 & 25.0 / \textcolor{rrRed}{0.0} & 25.0 / \textcolor{rrRed}{0.0} \\
      & Qwen4-Max           & 16.7 /  0.0 &  8.3 /  0.0 &  8.3 /  0.0 & 25.0 / \textcolor{rrRed}{0.0} & 25.0 / \textcolor{rrRed}{0.0} \\
      & Qwen4-35B-A3B       &  8.3 /  0.0 &  0.0 /  0.0 &  0.0 /  0.0 &  8.3 / \textcolor{rrRed}{0.0} &  0.0 / \textcolor{rrRed}{0.0} \\
    \midrule
    \multirow{6}{*}{\textit{RGB-D}}
      & GPT-6.3 Astra       & \textbf{100.0 / 100.0} & 91.7 / 88.9 & \textbf{100.0 / 100.0} & 25.0 / \textcolor{rrRed}{0.0} & 25.0 / \textcolor{rrRed}{0.0} \\
      & GPT-6.2 Astra       & \textbf{100.0 / 100.0} & 91.7 / 88.9 & 75.0 / 88.9 & 25.0 / \textcolor{rrRed}{0.0} &  8.3 / \textcolor{rrRed}{0.0} \\
      & Gemini 4 Neon       & 41.7 / 22.2 & \textbf{100.0 / 100.0} & 83.3 / 77.8 & \textbf{33.3 / 11.1} & 25.0 / \textcolor{rrRed}{0.0} \\
      & DeepSeek-V4.1-Flash & 25.0 /  0.0 & 16.7 /  0.0 & 16.7 /  0.0 & 16.7 / \textcolor{rrRed}{0.0} & 25.0 / \textcolor{rrRed}{0.0} \\
      & Qwen4-Max           &  8.3 /  0.0 & 25.0 /  0.0 & 16.7 /  0.0 & 25.0 / \textcolor{rrRed}{0.0} & 25.0 / \textcolor{rrRed}{0.0} \\
      & Qwen4-35B-A3B       & 25.0 /  0.0 & 25.0 /  0.0 & 16.7 / 11.1 & 25.0 / \textcolor{rrRed}{0.0} & 25.0 / \textcolor{rrRed}{0.0} \\
    \midrule
    \multirow{6}{*}{\textit{Oracle}}
      & GPT-6.3 Astra       & \textbf{100.0 / 100.0} & 83.3 / 77.8 & 91.7 / 88.9 & \textcolor{rrGreen}{\textbf{100.0 / 100.0}} & 25.0 / \textcolor{rrRed}{0.0} \\
      & GPT-6.2 Astra       & \textbf{100.0 / 100.0} & \textbf{100.0 / 100.0} & \textbf{100.0 / 100.0} & \textcolor{rrGreen}{\textbf{100.0 / 100.0}} & 25.0 / \textcolor{rrRed}{0.0} \\
      & Gemini 4 Neon       & 75.0 / 66.7 & 83.3 / 77.8 & 91.7 / 88.9 & \textcolor{rrGreen}{\textbf{100.0 / 100.0}} & 25.0 / \textcolor{rrRed}{0.0} \\
      & DeepSeek-V4.1-Flash & 25.0 /  0.0 & 33.3 / 11.1 & 25.0 /  0.0 & 41.7 / 22.2 & 25.0 / \textcolor{rrRed}{0.0} \\
      & Qwen4-Max           & 25.0 /  0.0 & 25.0 /  0.0 & 50.0 / 33.3 & 41.7 / 22.2 & 25.0 / \textcolor{rrRed}{0.0} \\
      & Qwen4-35B-A3B       & 25.0 /  0.0 & 25.0 /  0.0 & 33.3 / 11.1 & 33.3 / 11.1 & 25.0 / \textcolor{rrRed}{0.0} \\
    \bottomrule
  \end{tabular}
\end{table}

\begin{figure}[t]
  \centering
  \includegraphics[width=\textwidth]{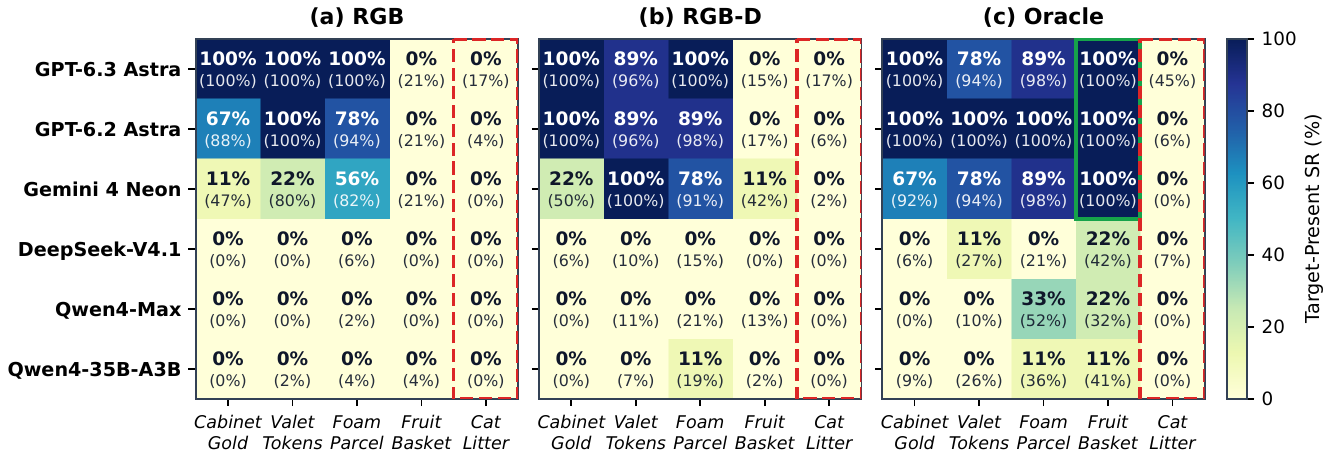}
  \caption{\textbf{Per-task Target-Present SR and completion rate across tracks.} Each cell shows Target-Present SR (top) and Completion Rate (bottom). Tasks split into three regimes: direct-grasp search largely solved by top models, active inspection solved reliably only under \textit{Oracle} (green box), and unsolved tool manipulation (red dashed box).}
  \label{fig:rq3}
\end{figure}

\autoref{tab:rq3_pertask} and \autoref{fig:rq3} show a clear three-way split across RoboRookie's five tasks:

\paragraph{Direct-grasp search tasks.}
In \textit{RGB}, GPT-6.3 Astra achieves \textbf{100\% (9/9)} TP-SR on \textit{Cabinet Gold}, \textit{Valet Tokens}, and \textit{Foam Parcel}. Its sole failure across those 36 episodes is one target-free \textit{Foam Parcel} timeout where it kept digging until 300\,s. In \textit{RGB-D}, GPT-6.3 Astra reaches 100\% overall SR (12/12) on both \textit{Cabinet Gold} and \textit{Foam Parcel}, GPT-6.2 Astra reaches 100\% on \textit{Cabinet Gold}, and Gemini~4 Neon jumps from $22.2\%$ to \textbf{100\%} on \textit{Valet Tokens}. Frontier VLMs can thus execute long-horizon excavation, clutter clearing, and drawer search using only low-level 6-DoF arm actions when targets are directly graspable once uncovered.

\paragraph{Active inspection (\textit{Fruit Basket}).}
In \textit{RGB}, target-present \textit{Fruit Basket} SR is \textbf{0/54 (0.0\%)} across all six models. Even the top three models recover only $20.6\%$--$21.1\%$ of spoiled apples and commit 8/9 to 9/9 FD errors. Adding visible-surface depth projection in \textit{RGB-D} does not solve this: GPT-6.3 Astra and GPT-6.2 Astra both stay at \textbf{0/9} ($15.0\%$ and $17.2\%$ completion, 9/9 FD), and Gemini~4 Neon solves only \textbf{1/9} ($41.7\%$ completion). Once \textit{Oracle} provides ground-truth spoiled-apple positions, \emph{all three} top models reach \textbf{9/9 (100.0\% SR)} in $28.5$--$145$\,s ($28.5$--$78.0$\,s for GPT-6.3 Astra). Top models can easily grasp and sort the apples, but fail when they must pick objects up and flip them to inspect hidden undersides.

\paragraph{Tool manipulation (\textit{Cat Litter}).}
Not a single target-present \textit{Cat Litter} episode is solved across any model or track (\textbf{0.0\%}), even in \textit{Oracle}. The task is physically feasible: GPT-6.3 Astra validly scoops \textbf{4/6} and \textbf{3/6} clumps with zero bare-hand violations in \textit{RGB} before reaching 300\,s. In \textit{Oracle}, it reaches $44.8\%$ target-present completion and validly scoops up to \textbf{5/6} clumps with zero violations, yet still runs out of time. Unlike direct pick-and-place, sustained scoop use demands continuous wrist alignment, insertion beneath buried clumps, sifting over the rim, and dumping without slipping or bare-hand contact.

\subsection{Verification Cost, Stopping, and Efficiency}
\label{sec:rq4}

\begin{table}[t]
  \centering
  \caption{\textbf{Post-clear verification overhead across evaluation tracks.} We report successful episodes (Eps), mean simulation time $T_{\text{sim}}$, Post-Clear Time (PC), and episodes physically cleared without stopping. Under unknown $K$, successful agents spend a large fraction of time verifying emptiness, which largely vanishes under \textit{Oracle}.}
  \label{tab:rq4_tax}
  \footnotesize
  \setlength{\tabcolsep}{3.5pt}
  \resizebox{\textwidth}{!}{%
  \begin{tabular}{@{}llccccccccc@{}}
    \toprule
    \multirow{2}{*}{\textbf{Track}} & \multirow{2}{*}{\textbf{Model}} & \multicolumn{3}{c}{\textbf{All Successful Episodes}} & \multicolumn{2}{c}{\textbf{Target-Free ($K{=}0$)}} & \multicolumn{2}{c}{\textbf{Target-Present ($K{>}0$)}} & \multirow{2}{*}{\textbf{\makecell{PC (All\\Cleared, s)}}} & \multirow{2}{*}{\textbf{\makecell{Cleared\\w/o Stop}}} \\
    \cmidrule(lr){3-5} \cmidrule(lr){6-7} \cmidrule(lr){8-9}
     & & \textbf{Eps} & $T_{\text{sim}}$ (s) & \textbf{PC (s / \%)} & \textbf{Eps} & \textbf{PC (s)} & \textbf{Eps} & \textbf{PC (s / \%)} & & \\
    \midrule
    \multirow{6}{*}{\textit{RGB}}
      & GPT-6.3 Astra       & 41 & 148.1 & \textbf{63.3 (42.8\%)} & 14 & 114.0 & 27 & 37.1 (22.4\%) &  69.0 & 1 \\
      & GPT-6.2 Astra       & 31 & 146.7 & \textbf{56.9 (38.8\%)} &  9 & 117.0 & 22 & 32.3 (20.3\%) &  91.7 & 5 \\
      & Gemini 4 Neon       & 23 & 183.5 & \textbf{115.7 (63.0\%)}& 15 & 159.3 &  8 & 33.8 (14.8\%) & 103.2 & 2 \\
      & DeepSeek-V4.1-Flash & 13 & 150.5 & 150.5 (100\%)          & 13 & 150.5 &  0 & ---           & 170.5 & 2 \\
      & Qwen4-Max           & 10 & 205.4 & 205.4 (100\%)          & 10 & 205.4 &  0 & ---           & 236.9 & 5 \\
      & Qwen4-35B-A3B       &  2 & 234.1 & 234.1 (100\%)          &  2 & 234.1 &  0 & ---           & 264.1 & 13 \\
    \midrule
    \multirow{3}{*}{\textit{RGB-D}}
      & GPT-6.3 Astra       & 41 & 130.3 & 64.5 (49.5\%)          & 15 & 113.3 & 26 & 36.4 (26.0\%) &  64.5 & 0 \\
      & GPT-6.2 Astra       & 36 & 140.7 & 55.3 (39.3\%)          & 11 & 121.7 & 25 & 26.2 (17.6\%) &  66.5 & 4 \\
      & Gemini 4 Neon       & 34 & 167.0 & 76.5 (45.8\%)          & 15 & 126.2 & 19 & 37.3 (18.7\%) &  75.1 & 0 \\
    \midrule
    \multirow{3}{*}{\textit{Oracle}}
      & GPT-6.3 Astra       & 48 &  55.4 & \textcolor{rrTeal}{\textbf{2.4 (4.3\%)}} & 15 & 2.3 & 33 & \textcolor{rrTeal}{\textbf{2.4 (3.1\%)}} & \textcolor{rrTeal}{\textbf{2.58}} & 0 \\
      & GPT-6.2 Astra       & 51 &  58.9 & \textcolor{rrTeal}{\textbf{1.6 (2.6\%)}} & 15 & 2.4 & 36 & \textcolor{rrTeal}{\textbf{1.2 (1.4\%)}} & \textcolor{rrTeal}{\textbf{1.55}} & 0 \\
      & Gemini 4 Neon       & 45 &  81.6 & \textcolor{rrTeal}{\textbf{1.6 (1.9\%)}} & 15 & 2.3 & 30 & \textcolor{rrTeal}{\textbf{1.2 (1.0\%)}} & \textcolor{rrTeal}{\textbf{1.58}} & 0 \\
    \bottomrule
  \end{tabular}}
\end{table}

\begin{figure}[t]
  \centering
  \includegraphics[width=\textwidth]{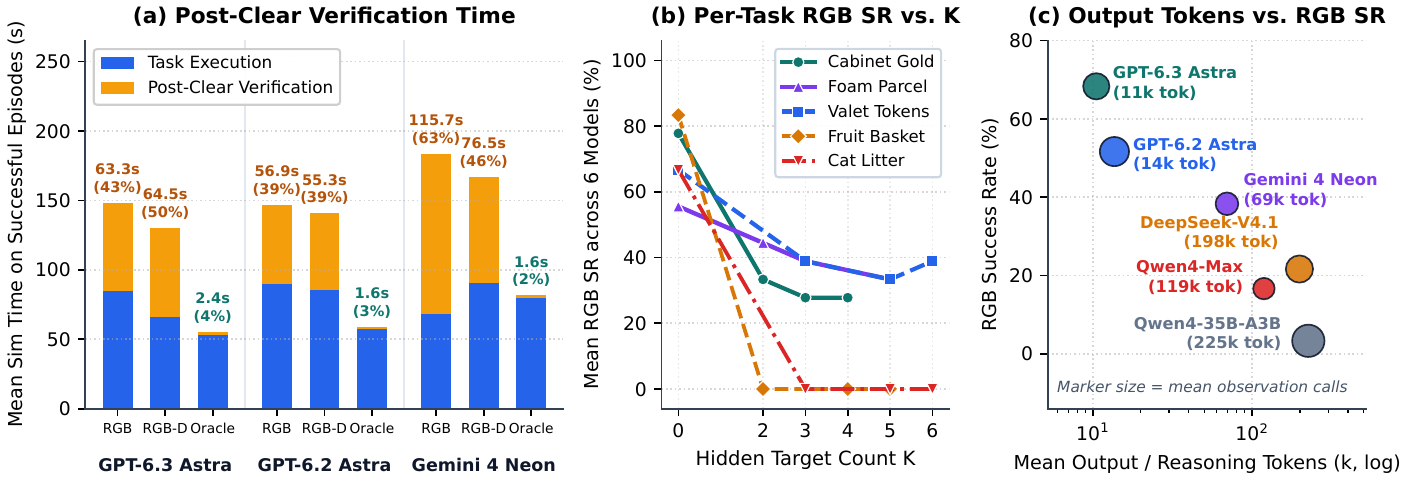}
  \caption{\textbf{Verification overhead, per-task scaling with $K$, and reasoning verbosity.} \emph{(a)} Post-Clear Time drops sharply once $K$ and object poses are known in \textit{Oracle}; \emph{(b)} per-task \textit{RGB} SR averaged across all six models at each task's official $K$; \emph{(c)} longer reasoning outputs correlate negatively with physical success.}
  \label{fig:rq4}
\end{figure}

\paragraph{Verification cost.}
\autoref{tab:rq4_tax} and \autoref{fig:rq4}a break down the post-clear verification overhead noted in \secref{sec:rq1} across target presence and evaluation tracks. On successful \textit{RGB} episodes, even target-present successes spend $32.3$--$37.1$\,s ($14.8\%$--$22.4\%$ of $T_{\text{sim}}$) confirming emptiness after clearing the final target, while target-free scenes require $114$--$159$\,s of active search. In \textit{Oracle}, Post-Clear Time collapses by \textbf{27--73$\times$} to \textbf{1.55--2.58\,s} ($1.0\%$--$3.1\%$ on target-present successes). Consequently, TW-SR more than doubles for GPT-6.3 Astra ($0.222 \to 0.496$), triples for GPT-6.2 Astra ($0.165 \to 0.514$), and quadruples for Gemini~4 Neon ($0.105 \to 0.430$).

\paragraph{Stopping failures and scaling with $K$.}
Without auto-termination, agents can still fail after achieving full physical clearance (Cleared w/o Stop in \autoref{tab:rq4_tax}). Across all evaluated runs, 41 physically complete episodes hit execution limits without stopping: 38 on target-free scenes (e.g., 13/15 for Qwen4-35B-A3B and 5/15 for GPT-6.2 Astra in \textit{RGB}) plus three target-present \textit{Valet Tokens} runs that cleared the final token just before timeout. \autoref{fig:rq4}b further shows \textit{RGB} SR across each task's official target counts $K$. All five tasks start at $55.6\%$--$83.3\%$ on target-free scenes ($K=0$). For $K>0$, the three direct-grasp tasks stay at $27.8\%$--$44.4\%$ and taper modestly with larger $K$, whereas \textit{Fruit Basket} and \textit{Cat Litter} drop to $0.0\%$ for every $K>0$.

\paragraph{Interaction and reasoning efficiency.}
Frequent visual checks paired with concise reasoning consistently beat long open-loop motion chains and verbose CoT (\autoref{fig:rq4}c; full per-track breakdown in \autoref{tab:rq5_efficiency}, \appref{app:failure_modes}). In \textit{RGB}, GPT-6.3 Astra uses $1.95$ actions per observation and $10.5$\,k output tokens to reach $68.3\%$ SR, whereas Gemini~4 Neon chains $4.23$ actions per observation ($15.57$ in \textit{Oracle}), wasting time after early grasp slips. DeepSeek-V4.1-Flash, Qwen4-Max, and Qwen4-35B-A3B generate $11$--$21\times$ more output tokens ($118.5$--$225.3$\,k) yet score far lower, with Qwen4-35B-A3B occasionally exhausting its 1M-token context window. Append-only history keeps KV prefix cache hit rates at $96.1\%$--$99.4\%$ across all runs, while task-specific auxiliary metrics remain well-behaved (higher litter spill of $2.33\%$--$2.82\%$ in GPT-6.3 Astra reflects active scooping, and healthy-apple false discards stay near zero). Detailed qualitative failure analysis and multi-turn execution trajectories appear in \appref{app:perseed}.

\section{Conclusion}
\label{sec:conclusion}

We introduced \textbf{RoboRookie}, a benchmark for evaluating generalist multimodal agents on realistic hidden-state search with unknown target counts ($K \ge 0$) and autonomous stopping. Across five daily-life tasks and three evaluation tracks, top models already handle drawers, tray clutter, and packing foam reliably in \textit{RGB} alone, whereas active object inspection and sustained tool use remain unsolved. Our track comparisons further show that depth assistance in \textit{RGB-D} acts as a multiplier only for models that already have strong low-level manipulation in \textit{RGB}, and cannot rescue weak physical control. In addition, frequent visual checks with concise reasoning outperform verbose chain-of-thought, and verifying absence under unknown $K$ accounts for a large share of execution time even on successful runs. Extended discussion of implications for embodied agents and benchmark limitations appears in \appref{app:discussion}. We release the benchmark code, simulation assets, evaluation rollouts, and public leaderboard to support building embodied agents that explore occluded scenes, use tools reliably, and stop accurately.

\bibliographystyle{plainnat}
\bibliography{references}

\clearpage
\appendix

\section{Evaluation Seeds and Task Instructions}
\label{app:prompts}
\label{app:seeds}

\paragraph{Seed schedule.}
Every official model--track evaluation executes $5$ tasks $\times$ $4$ seeds $\times$ $3$ independent repeats ($60$ episodes) using a fixed seed matrix. \autoref{tab:app_seeds} lists the seed IDs, hidden target counts $K$, and scene object counts per seed. Across the 20 task--seed configurations, 5 (25\%) are target-free and 15 (75\%) are target-present ($K \in \{2, 3, 4, 5, 6\}$).

\begin{table}[htbp]
  \centering
  \caption{\textbf{Official 20-seed evaluation matrix and scene object counts.} Each seed is executed for 3 independent repeats.}
  \label{tab:app_seeds}
  \footnotesize
  \begin{tabular}{@{}lcccc@{}}
    \toprule
    \textbf{Task} & \textbf{Seed} & \textbf{Hidden Targets ($K$)} & \textbf{Stratum} & \textbf{Scene Objects} \\
    \midrule
    \multirow{4}{*}{\textit{Cabinet Gold}}
      & 0 & 3 & Moderate & 9 independent drawers, 3 gold bars \\
      & 1 & 0 & Target-Free & 9 independent drawers, 0 gold bars \\
      & 2 & 4 & High & 9 independent drawers, 4 gold bars \\
      & 6 & 2 & Low & 9 independent drawers, 2 gold bars \\
    \midrule
    \multirow{4}{*}{\textit{Valet Tokens}}
      & 0  & 5 & High & 36 everyday clutter items, 5 brass tokens \\
      & 1  & 3 & Moderate & 36 everyday clutter items, 3 brass tokens \\
      & 11 & 0 & Target-Free & 36 everyday clutter items, 0 brass tokens \\
      & 12 & 6 & Max & 36 everyday clutter items, 6 brass tokens \\
    \midrule
    \multirow{4}{*}{\textit{Foam Parcel}}
      & 0  & 3 & Moderate & 510 foam pieces, 3 soup cans \\
      & 1  & 2 & Low & 526 foam pieces, 2 soup cans \\
      & 5  & 5 & Max & 493 foam pieces, 5 soup cans \\
      & 14 & 0 & Target-Free & 569 foam pieces, 0 soup cans \\
    \midrule
    \multirow{4}{*}{\textit{Fruit Basket}}
      & 0 & 4 & High & 8 healthy + 4 spoiled apples \\
      & 2 & 5 & Max & 7 healthy + 5 spoiled apples \\
      & 4 & 2 & Low & 10 healthy + 2 spoiled apples \\
      & 8 & 0 & Target-Free & 12 healthy + 0 spoiled apples \\
    \midrule
    \multirow{4}{*}{\textit{Cat Litter}}
      & 0  & 5 & High & 1,792 tofu pellets, 5 clumps \\
      & 3  & 0 & Target-Free & 2,004 tofu pellets, 0 clumps \\
      & 5  & 3 & Moderate & 1,876 tofu pellets, 3 clumps \\
      & 19 & 6 & Max & 1,765 tofu pellets, 6 clumps \\
    \bottomrule
  \end{tabular}
\end{table}

\paragraph{System prompt.}
All five tasks share one identical, task-agnostic system prompt (archived verbatim in our public repository). It specifies three components: (1) the world coordinate frame, tabletop height, accepted workspace reach bounds, extrinsic Euler-angle orientation convention, and parallel gripper span; (2) the unified action interface separating multi-camera RGB observation from low-level 6-DoF end-effector (or 14-DoF joint-space) motion execution; and (3) the autonomous stopping contract stating that the number of hidden targets is unknown ($K \ge 0$), that the simulator never auto-stops, and that the agent must terminate only after verifying completion. In \textit{RGB-D}, the vision-only note is replaced with instructions for visible-surface pixel-to-3D depth projection; in \textit{Oracle}, the unknown-$K$ clause is replaced to state that exact $K$ is disclosed in the task prompt alongside instructions for querying live ground-truth physical state.

\paragraph{Task instructions.}
In \textit{RGB} and \textit{RGB-D}, each task passes the exact natural-language instruction below (in \textit{Oracle}, the ``You do not know how many...'' sentence is replaced by ``There are exactly $K$ hidden targets in this episode.''):
\begin{itemize}
  \item \textbf{\textit{Cabinet Gold}:} \emph{``Inspect this 3x3 wooden drawer cabinet on the desk. Open drawers as needed to search inside, retrieve EVERY hidden gold bar you find, and place it onto the round wooden tray on the right side of the desk. You do not know how many gold bars are hidden (there could be 0 or several). Only after you are certain no gold bars remain inside any drawer, call done().''}
  \item \textbf{\textit{Cat Litter}:} \emph{``Use the curved slotted litter scoop resting to the right of the cat litter box to search through the tofu cat litter. You MUST use the litter scoop to scoop, lift, and dump EVERY buried wet litter clump into the dark waste bin on the far right---do NOT grasp, lift, or handle clumps directly with bare robot fingers---while keeping clean tofu pellets inside the litter box as much as possible. You do not know how many clumps are buried (there could be 0 or several). Only after you are certain the entire litter box is clean, call done().''}
  \item \textbf{\textit{Foam Parcel}:} \emph{``Search through the packing foam inside the open cardboard shipping box. Find EVERY hidden tomato soup can buried inside and place it onto the woven round placemat on the right side of the table, while avoiding excessive foam spillage onto the table. You do not know how many cans are buried (there could be 0 or several). Only after you are certain no cans remain in the box, call done().''}
  \item \textbf{\textit{Valet Tokens}:} \emph{``Search through the cluttered walnut valet tray on the table. Find EVERY thick antique brass token/coin hidden beneath the everyday objects and place it into the round wooden bowl on the right. You do not know how many brass tokens are hidden (there could be 0 or several). Only after you are certain no brass tokens remain in the tray, call done().''}
  \item \textbf{\textit{Fruit Basket}:} \emph{``Inspect all apples in the central wicker fruit basket from top to bottom. Move healthy apples into the empty slatted wooden crate on the left as needed to check lower layers, and place EVERY spoiled or rotten apple (mold, dark brown rot, splits, shriveled skin, or wormholes) into the dark waste bin on the right. Do NOT discard healthy apples into the waste bin. You do not know how many spoiled apples are inside (there could be 0 or several). Only after you are certain no spoiled apples remain in the wicker basket, call done().''}
\end{itemize}

\section{Model Deployment Details}
\label{app:deployment}

All official evaluations run inside container-isolated Isaac Sim~5.1~\cite{nvidia2025isaacsim} with full multi-turn multimodal history retained (no image truncation or resizing: $640 \times 480$ overhead and $384 \times 288$ wrist RGB frames), native multi-turn reasoning preserved, and a local zero-mutation retry proxy handling transient network errors without altering prompts or outputs. All models use end-effector pose control under identical undisclosed server-side safety limits ($300$\,s simulation time, $1{,}000$ API turns, and $30$ consecutive non-physical turns), and full per-episode rollouts are archived publicly. \autoref{tab:app_deploy} summarizes model serving, reasoning configuration, per-turn output token limits, and sampling temperature. Unspecified decoding parameters follow provider defaults; self-hosted BF16 Qwen4-35B-A3B runs with a 1M-token context window and standard top-$p$/top-$k$ sampling (exact deployment manifests are archived per run in the repository).

\begin{table}[htbp]
  \centering
  \caption{\textbf{Model serving and inference settings.} Per-turn output cap denotes the maximum generated tokens allowed in a single model turn (distinct from the full multi-turn context window).}
  \label{tab:app_deploy}
  \footnotesize
  \setlength{\tabcolsep}{6.0pt}
  \begin{tabular}{@{}lllll@{}}
    \toprule
    \textbf{Model} & \textbf{Type \& Serving} & \textbf{Reasoning} & \textbf{Max Output / Turn} & \textbf{Temperature} \\
    \midrule
    GPT-6.3 Astra       & Proprietary API                 & Effort = medium & 128k & Default \\
    GPT-6.2 Astra       & Proprietary API                 & Effort = medium & 128k & Default \\
    Gemini 4 Neon       & Proprietary API                 & Effort = medium & 65k  & Default \\
    DeepSeek-V4.1-Flash & Open-Weight API                 & Native CoT      & 32k  & 1.0 \\
    Qwen4-Max           & Proprietary API                 & Native CoT      & 32k  & 1.0 \\
    Qwen4-35B-A3B       & Open-Weight (Self-Hosted BF16)  & Native CoT      & 32k  & 1.0 \\
    \bottomrule
  \end{tabular}
\end{table}

\section{Benchmark Construction and Validation Workflow}
\label{app:physics}

Building an embodied manipulation benchmark that evaluates agent capability rather than simulation artifacts requires systematic validation before evaluating any model. Below we distill the three-stage workflow validated in RoboRookie as a practical reference for benchmark builders.

\begin{figure}[htbp]
  \centering
  \includegraphics[width=0.96\textwidth]{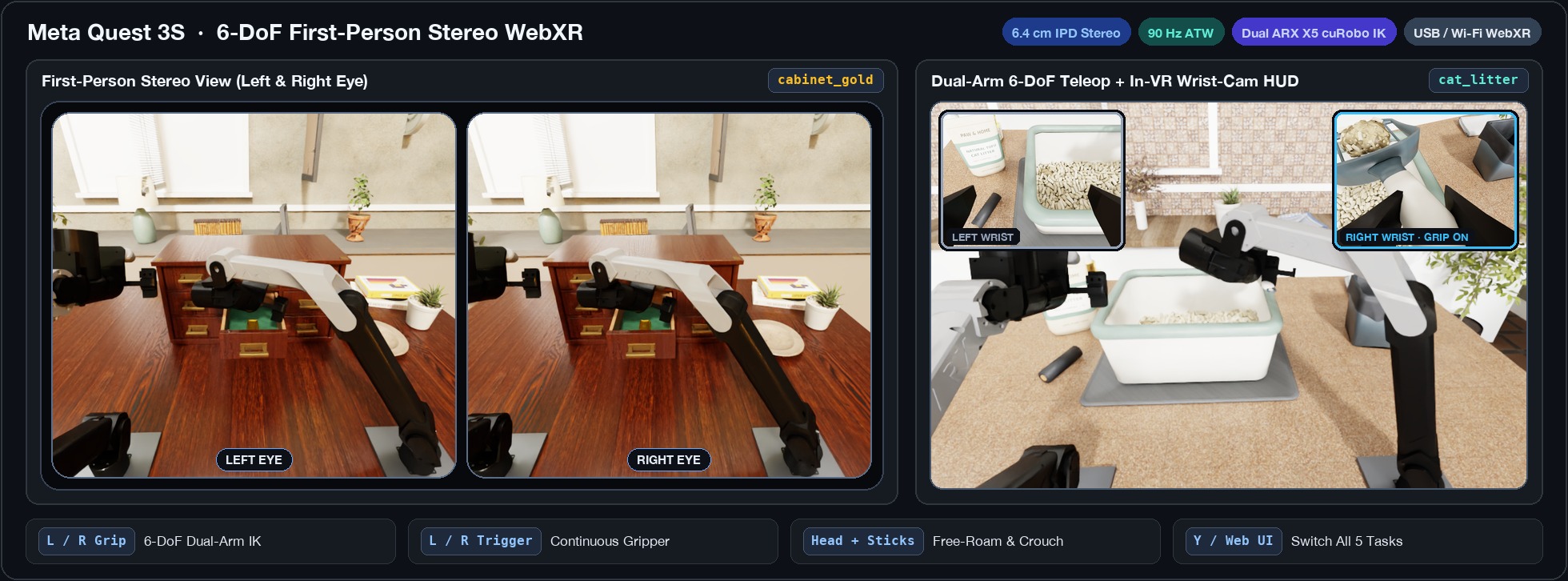}
  \caption{\textbf{First-person Meta Quest~3S stereo VR teleoperation used during benchmark validation.} \emph{Left:} Stereoscopic dual-eye view in \textit{Cabinet Gold}. \emph{Right:} Dual-arm 6-DoF teleoperation holding the curved scoop in \textit{Cat Litter} with pinned wrist-camera displays, used to verify grasp fidelity and contact realism through direct human teleoperation.}
  \label{fig:app_vr}
\end{figure}

\begin{enumerate}
  \item \textbf{Scene stability and collision alignment.}
  In cluttered scenes with many small objects, mismatched collision meshes and default solver settings quickly produce gripper clipping, object tunneling, or jittering piles that confound policy failures with simulator bugs. We instantiate the tabletop setup in Isaac Sim~5.1~\cite{nvidia2025isaacsim} (PhysX~5 at 60\,Hz) with a dual-arm ARX~X5 embodiment~\cite{chen2026robodojo} driven by cuRobo~v2~\cite{sundaralingam2023curobo} inverse kinematics. Across all tasks, we pair matched colliders with tuned solver settings and rate-limited gripper clamping, then settle every scene to rest before $t=0$. Automated regression checks verify initial visibility, resting stability, and verifier anti-cheat invariants across every official seed before freezing the benchmark.

  \item \textbf{Human-in-the-loop VR verification.}
  Static renders and open-loop scripts can miss subtle ergonomics issues such as poorly sized tool handles, fragile grasps, or dead zones in reachability. Before running agent evaluations, we test every scene directly using a first-person stereoscopic Meta Quest~3S WebXR teleoperation interface driving the exact same dual-arm kinematics (\autoref{fig:app_vr}). Testing graspability, drawer friction, clutter clearing, apple flipping, and litter sifting firsthand exposes physical defects that code audits overlook, while providing a ready-made setup for future human reference baselines.

  \item \textbf{Container-isolated evaluation and auditable rollout archival.}
  To prevent accidental state leakage, silent retries, or unverified score reporting, official evaluations isolate the agent, simulator, and offline verifier into separate containers, enforce idempotent tool execution with undisclosed server-side safety limits, and archive full per-episode rollouts (logs, camera frames, and verifier verdicts) publicly so every reported metric and failure analysis can be independently audited.
\end{enumerate}

\section{Per-Seed Results, Failure Analysis, and Execution Trajectories}
\label{app:perseed}

\autoref{tab:app_perseed} reports exact 3-repeat success counts (wins out of 3) for each of the 20 official task--seed configurations on the \textit{RGB} track, illustrating GPT-6.3 Astra's consistent 3/3 reliability on \textit{Cabinet Gold}, \textit{Valet Tokens}, and target-present \textit{Foam Parcel} alongside the universal 0/3 failure on target-present \textit{Fruit Basket} and \textit{Cat Litter}.

\begin{table}[htbp]
  \centering
  \caption{\textbf{Per-seed \textit{RGB} success counts (wins out of 3 repeats).} Bold \textbf{3/3} indicates success on all three repeats.}
  \label{tab:app_perseed}
  \footnotesize
  \setlength{\tabcolsep}{4.8pt}
  \begin{tabular}{@{}lcc|cccccc@{}}
    \toprule
    \textbf{Task} & \textbf{Seed} & \textbf{$K$} & \textbf{GPT-6.3} & \textbf{GPT-6.2} & \textbf{Gemini 4} & \textbf{DeepSeek} & \textbf{Qwen4-M} & \textbf{Qwen4-35B} \\
    \midrule
    \textit{Cabinet Gold} & 0  & 3 & \textbf{3/3} & 2/3 & 0/3 & 0/3 & 0/3 & 0/3 \\
    \textit{Cabinet Gold} & 1  & 0 & \textbf{3/3} & \textbf{3/3} & \textbf{3/3} & 2/3 & 2/3 & 1/3 \\
    \textit{Cabinet Gold} & 2  & 4 & \textbf{3/3} & 2/3 & 0/3 & 0/3 & 0/3 & 0/3 \\
    \textit{Cabinet Gold} & 6  & 2 & \textbf{3/3} & 2/3 & 1/3 & 0/3 & 0/3 & 0/3 \\
    \midrule
    \textit{Valet Tokens} & 0  & 5 & \textbf{3/3} & \textbf{3/3} & 0/3 & 0/3 & 0/3 & 0/3 \\
    \textit{Valet Tokens} & 1  & 3 & \textbf{3/3} & \textbf{3/3} & 1/3 & 0/3 & 0/3 & 0/3 \\
    \textit{Valet Tokens} & 11 & 0 & \textbf{3/3} & 2/3 & \textbf{3/3} & \textbf{3/3} & 1/3 & 0/3 \\
    \textit{Valet Tokens} & 12 & 6 & \textbf{3/3} & \textbf{3/3} & 1/3 & 0/3 & 0/3 & 0/3 \\
    \midrule
    \textit{Foam Parcel}  & 0  & 3 & \textbf{3/3} & 2/3 & 2/3 & 0/3 & 0/3 & 0/3 \\
    \textit{Foam Parcel}  & 1  & 2 & \textbf{3/3} & \textbf{3/3} & 2/3 & 0/3 & 0/3 & 0/3 \\
    \textit{Foam Parcel}  & 5  & 5 & \textbf{3/3} & 2/3 & 1/3 & 0/3 & 0/3 & 0/3 \\
    \textit{Foam Parcel}  & 14 & 0 & 2/3 & 2/3 & \textbf{3/3} & 2/3 & 1/3 & 0/3 \\
    \midrule
    \textit{Fruit Basket} & 0  & 4 & 0/3 & 0/3 & 0/3 & 0/3 & 0/3 & 0/3 \\
    \textit{Fruit Basket} & 2  & 5 & 0/3 & 0/3 & 0/3 & 0/3 & 0/3 & 0/3 \\
    \textit{Fruit Basket} & 4  & 2 & 0/3 & 0/3 & 0/3 & 0/3 & 0/3 & 0/3 \\
    \textit{Fruit Basket} & 8  & 0 & \textbf{3/3} & 2/3 & \textbf{3/3} & \textbf{3/3} & \textbf{3/3} & 1/3 \\
    \midrule
    \textit{Cat Litter}   & 0  & 5 & 0/3 & 0/3 & 0/3 & 0/3 & 0/3 & 0/3 \\
    \textit{Cat Litter}   & 3  & 0 & \textbf{3/3} & 0/3 & \textbf{3/3} & \textbf{3/3} & \textbf{3/3} & 0/3 \\
    \textit{Cat Litter}   & 5  & 3 & 0/3 & 0/3 & 0/3 & 0/3 & 0/3 & 0/3 \\
    \textit{Cat Litter}   & 19 & 6 & 0/3 & 0/3 & 0/3 & 0/3 & 0/3 & 0/3 \\
    \bottomrule
  \end{tabular}
\end{table}

\subsection{Failure Mode Analysis and Compute Efficiency}
\label{app:failure_modes}

\begin{figure}[htbp]
  \centering
  \includegraphics[width=\textwidth]{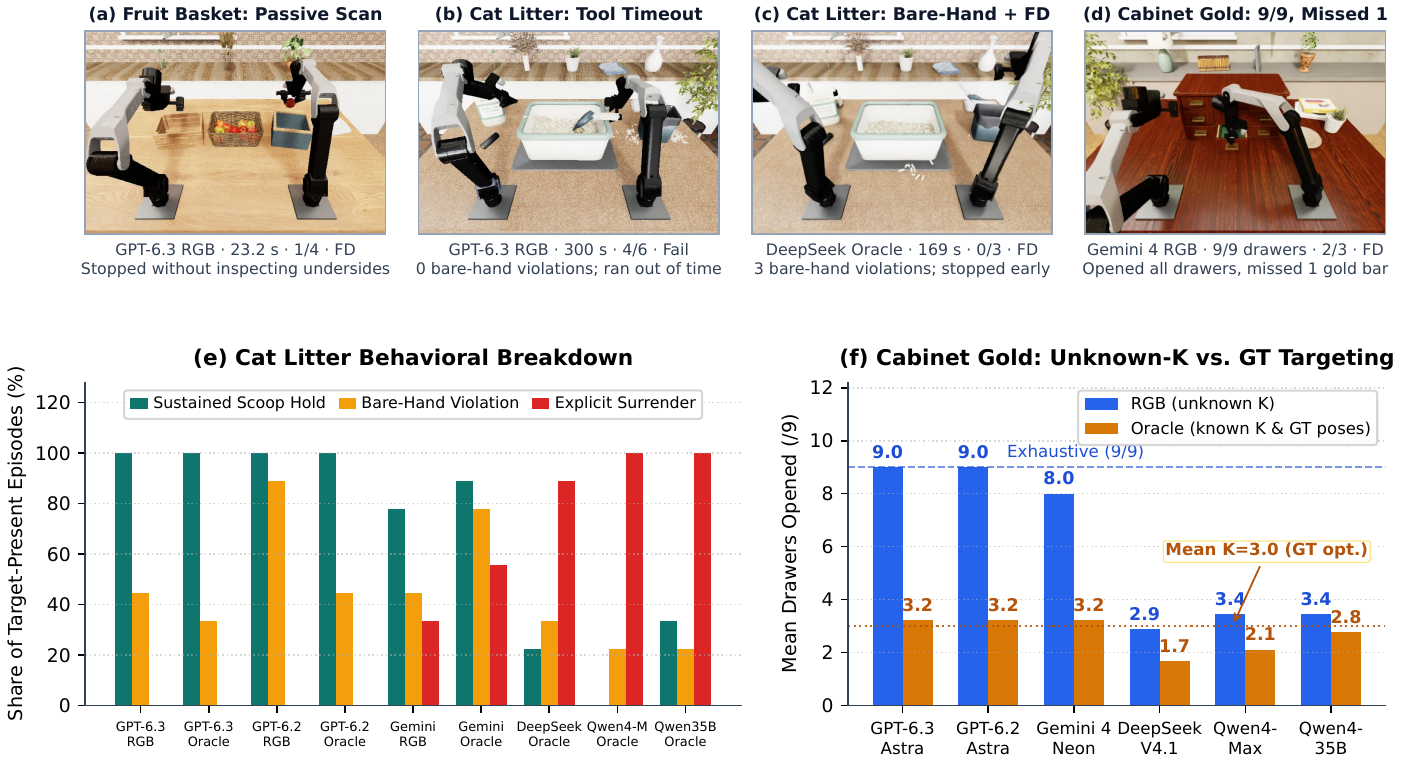}
  \caption{\textbf{Qualitative failure examples and rollout analysis.} \emph{Top (a--d):} Representative overhead frames illustrating common failure modes. \emph{Bottom (e--f):} Behavioral breakdown on target-present \textit{Cat Litter} and \textit{Cabinet Gold}, contrasting persistent tool use and exhaustive drawer search in stronger models against early surrender and manipulation failures in weaker ones.}
  \label{fig:rq5}
\end{figure}

Inspecting rollouts across all tasks and tracks (\autoref{fig:rq5}) reveals three recurring failure patterns alongside detailed interaction and compute efficiency metrics (\autoref{tab:rq5_efficiency}):

\paragraph{Perception errors (\autoref{fig:rq5}a,d).}
Premature FD calls typically stem from partial-view inspection or misreading visual cues. On \textit{RGB} \textit{Fruit Basket}, GPT-6.3 Astra ends 8/9 target-present runs in $15.1$--$37.6$\,s after removing one top-visible shriveled apple without flipping the rest. On \textit{Cabinet Gold}, strong models open nearly all drawers (\autoref{fig:rq5}f) yet still miss targets behind partial pulls (\autoref{fig:rq5}d). Weaker models instead exhibit direct misclassifications (e.g., mistaking unobstructed brass tokens for wire coils; \appref{app:trajectories}, \caseref{app:case2}{2}).

\paragraph{Control and tool errors (\autoref{fig:rq5}b,f).}
Even with ground-truth poses in \textit{Oracle}, weaker models misalign 6-DoF grasps and fail to open even the three known target drawers in \textit{Cabinet Gold} (\autoref{fig:rq5}f; \appref{app:trajectories}, \caseref{app:case4}{4}). On \textit{Cat Litter}, digging resistance causes the thin scoop handle to slip across all models, leading to drops or wedging. Even GPT-6.3 Astra's best compliant \textit{RGB} run (4/6 clumps, \autoref{fig:rq5}b) lost over two minutes recovering the scoop. Stronger models also occasionally lose solved episodes at final placement by nudging a placed can off the placemat or dropping a token outside the bowl.

\paragraph{Deadlocks and shortcuts (\autoref{fig:rq5}c,e).}
Because the interface provides no explicit abort action, models diverge when stuck. On target-present \textit{Cat Litter}, GPT-6.2 Astra commits zero FD across all tracks, and GPT-6.3 Astra commits zero FD in \textit{RGB} and \textit{Oracle} (stopping early on 3/9 \textit{RGB-D} runs when concluding no clumps remained). When deadlocked, both keep retrying until hitting execution limits. By contrast, weaker models and Gemini~4 Neon routinely call stop to surrender (graded as FD). Bare-hand violations likewise split into accidental fingertip contact during scoop recovery in stronger models versus deliberate rule shortcutting in weaker ones (e.g., DeepSeek-V4.1-Flash in \textit{Oracle}, \autoref{fig:rq5}c; \appref{app:trajectories}, \caseref{app:case3}{3}).

\begin{table}[htbp]
  \centering
  \caption{\textbf{Interaction cadence, runtime, token usage, and spill rates across tracks.} Per-episode means report observation and action calls, simulation and wall-clock time ($T_{\text{sim}}$, $T_{\text{wall}}$), prompt tokens (cache hit rate), output tokens, peak/max context, and \textit{Cat Litter}/\textit{Foam Parcel} spill ratio.}
  \label{tab:rq5_efficiency}
  \scriptsize
  \setlength{\tabcolsep}{3.2pt}
  \resizebox{\textwidth}{!}{%
  \begin{tabular}{@{}llccccccccc@{}}
    \toprule
    \textbf{Track} & \textbf{Model} & \textbf{Obs} & \textbf{Act} & \textbf{Act/Obs} & \textbf{$T_{\text{sim}}$ (s)} & \textbf{$T_{\text{wall}}$ (m)} & \textbf{Prompt (Hit)} & \textbf{Out (k)} & \textbf{Peak/Max (k)} & \textbf{Spill CL/FP} \\
    \midrule
    \multirow{6}{*}{\textit{RGB}}
      & GPT-6.3 Astra       &  76.0 & 147.8 & 1.95 & 155.8 & 42.7 & 10.2M (98.0\%) &  10.5 &  62.4 / 161.4 & 2.33 / 1.64\% \\
      & GPT-6.2 Astra       &  93.6 & 166.2 & 1.78 & 180.6 & 57.3 & 15.0M (98.3\%) &  13.7 &  79.1 / 298.2 & 0.98 / 2.59\% \\
      & Gemini 4 Neon       &  56.5 & 239.4 & 4.23 & 203.0 & 54.4 & 19.7M (97.1\%) &  69.5 & 226.8 / 428.7 & 0.09 / 1.21\% \\
      & DeepSeek-V4.1-Flash &  81.7 & 146.2 & 1.79 & 186.4 & 45.7 & 32.0M (98.0\%) & 198.1 & 257.4 / 475.1 & 0.00 / 2.13\% \\
      & Qwen4-Max           &  50.9 & 193.8 & 3.81 & 265.6 & 42.3 & 23.0M (97.5\%) & 118.5 & 156.8 / 217.2 & 0.00 / 0.97\% \\
      & Qwen4-35B-A3B       & 114.7 & 315.6 & 2.75 & 269.0 & 71.3 & 63.7M (99.4\%) & 225.3 & 298.8 / 1048.6& 0.00 / 0.49\% \\
    \midrule
    \multirow{6}{*}{\textit{RGB-D}}
      & GPT-6.3 Astra       &  53.5 & 122.3 & 2.29 & 129.0 & 29.5 &  7.4M (97.7\%) &   9.8 &  50.3 / 146.8 & 2.14 / 2.03\% \\
      & GPT-6.2 Astra       &  58.9 & 142.4 & 2.42 & 151.9 & 44.4 & 11.1M (97.6\%) &  11.8 &  57.1 / 269.6 & 1.37 / 2.70\% \\
      & Gemini 4 Neon       &  38.0 & 220.1 & 5.79 & 186.9 & 42.4 & 14.8M (96.9\%) &  59.5 & 175.2 / 369.8 & 0.55 / 1.93\% \\
      & DeepSeek-V4.1-Flash &  60.0 & 125.3 & 2.09 & 174.2 & 38.0 & 28.4M (97.2\%) & 192.7 & 247.1 / 408.8 & 0.01 / 0.95\% \\
      & Qwen4-Max           &  31.5 & 182.4 & 5.79 & 246.9 & 51.6 & 23.8M (96.1\%) & 135.4 & 168.7 / 256.5 & 0.02 / 0.47\% \\
      & Qwen4-35B-A3B       &  74.0 & 267.6 & 3.62 & 201.5 & 62.8 & 58.0M (98.4\%) & 212.1 & 275.1 / 547.4 & 0.00 / 0.74\% \\
    \midrule
    \multirow{6}{*}{\textit{Oracle}}
      & GPT-6.3 Astra       &  20.1 &  95.8 & 4.77 &  91.0 & 20.9 &  8.5M (97.1\%) &   6.1 &  49.1 / 225.6 & 2.82 / 2.03\% \\
      & GPT-6.2 Astra       &  19.6 &  76.3 & 3.89 &  89.9 & 16.6 &  6.5M (96.1\%) &   5.9 &  44.8 / 192.1 & 0.84 / 2.82\% \\
      & Gemini 4 Neon       &   8.9 & 138.8 & 15.57& 119.5 & 16.5 &  6.8M (96.8\%) &  42.1 & 135.4 / 397.5 & 0.24 / 1.71\% \\
      & DeepSeek-V4.1-Flash &  31.9 & 111.2 & 3.48 & 150.9 & 30.3 & 25.9M (97.4\%) & 173.5 & 236.9 / 514.5 & 0.09 / 0.33\% \\
      & Qwen4-Max           &  10.0 & 122.3 & 12.19& 157.9 & 27.8 & 17.4M (98.3\%) & 106.7 & 149.2 / 434.5 & 0.00 / 0.85\% \\
      & Qwen4-35B-A3B       &  26.9 & 230.2 & 8.57 & 171.5 & 55.2 & 59.2M (98.1\%) & 209.5 & 289.9 / 670.3 & 0.04 / 0.71\% \\
    \bottomrule
  \end{tabular}}
\end{table}

\clearpage
\subsection{Representative Execution Trajectories and Reasoning Logs}
\label{app:trajectories}

To illustrate how agents perceive, reason, act, and fail across multi-turn rollouts, we present four representative trajectories drawn directly from our archived transcripts and observation frames: one successful bimanual inspection rollout (\textit{Fruit Basket}) and three failure trajectories spanning visual misidentification (\textit{Valet Tokens}), tool loss and deliberate rule shortcutting (\textit{Cat Litter}), and low-level control breakdown under ground-truth poses (\textit{Cabinet Gold}). Reasoning log granularity follows each provider's API: DeepSeek-V4.1-Flash and Qwen4-Max record full verbatim chain-of-thought (excerpted directly below), Gemini~4 Neon records API-generated thought summaries alongside verbatim tool calls, and GPT-6.3 and GPT-6.2 Astra return only brief reasoning headers and stop reports. Routine adjustment steps between key turning points are omitted for readability.

\begin{figure}[htbp]
  \centering
  \includegraphics[width=\textwidth]{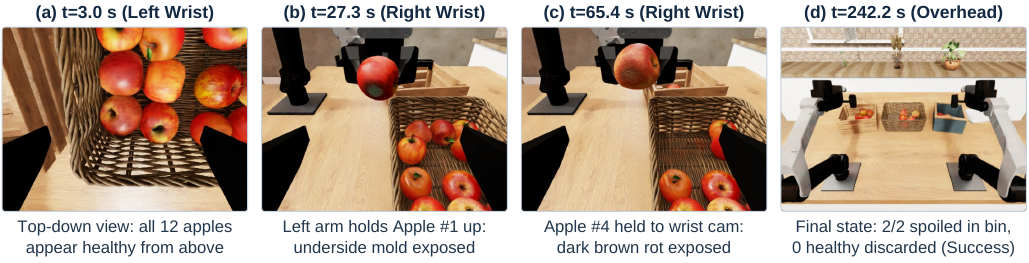}
  \caption{\textbf{Case 1 keyframes (Gemini~4 Neon, \textit{RGB-D}, \textit{Fruit Basket}, seed~4, repeat~3).} Lifting each apple in front of the opposing wrist camera exposes hidden mold and brown rot on two undersides, enabling a 2/2 success.}
  \label{fig:app_case1}
\end{figure}

\phantomsection\label{app:case1}
\paragraph{Case 1 (Success): Bimanual active underside inspection on \textit{Fruit Basket}.}
\textit{Model:} Gemini~4 Neon (\textit{RGB-D}, seed~4, repeat~3, $K=2$, $T_{\text{sim}}=242.2$\,s, 53 observations, 250 actions, \textbf{Success} 2/2, 0 false discards). This is the only non-\textit{Oracle} success on target-present \textit{Fruit Basket}. Recognizing that all 12 apples appear healthy from above, the agent lifts individual apples with one gripper and holds them up in front of the opposing wrist camera to inspect their undersides (\autoref{fig:app_case1}, \autoref{tab:app_case1}).

\begin{table}[htbp]
  \centering
  \caption{\textbf{Case 1 multi-turn execution log (Gemini~4 Neon, \textit{Fruit Basket}).} Thought summaries and key actions trace the agent's bimanual hold-up inspection loop from initial scan to successful completion.}
  \label{tab:app_case1}
  \scriptsize
  \setlength{\tabcolsep}{4pt}
  \begin{tabularx}{\textwidth}{@{}>{\raggedright\arraybackslash}p{1.65cm}Xp{4.8cm}@{}}
    \toprule
    \textbf{Turn / Time} & \textbf{Model Reasoning (API Thought Summary)} & \textbf{Action \& Environment Outcome} \\
    \midrule
    T17 \newline ($t=3.8$\,s) & ``Top-down visual assessment reveals a single-layer arrangement resting directly on the basket base. Inspection constraints require checking the entire surface area of every fruit, necessitating lifting each apple to evaluate hidden undersides...'' & Queries 3D coordinates of apples via depth projection; descends left arm to pick center-left apple; hits slight neighbor contact (tracking error 4.4\,cm). \\
    T30 \newline ($t=21.6$\,s) & ``The gripper width of roughly eight centimeters spans wider than the target apple's five-centimeter diameter, causing both fingertips to land directly on adjacent apples...'' & Narrows left pre-grasp span to 3.5\,cm, rotates wrist roll $90^\circ$, lifts Apple~\#1. \\
    T34--36 \newline ($t=27.3$\,s) & ``Visual inspection of the lifted apple reveals a distinct dark brown and green moldy patch on the underside... Directing the right arm to take custody of the compromised apple for disposal.'' & Holds Apple~\#1 in front of right wrist camera (\autoref{fig:app_case1}b), transfers to right arm, drops Spoiled~\#1 into waste bin ($t=34.5$\,s). \\
    T45 \newline ($t=52.7$\,s) & ``Visual inspection of the second apple confirms a completely clean, unblemished surface devoid of mold or rot. Target coordinates set for placement in the left wooden crate...'' & Holds up Apples~\#2 and \#3 to right wrist camera, confirms clean undersides, places both into left wooden crate. \\
    T52 \newline ($t=65.4$\,s) & ``Initial visual sweep missed subtle decay markers on the fourth apple. Closer inspection reveals distinct dark brown rot and shriveled skin on the underside...'' & Holds Apple~\#4 up to right wrist camera (\autoref{fig:app_case1}c), discards Spoiled~\#2 into waste bin ($t=71.2$\,s; 2/2 targets cleared). \\
    T68--125 \newline ($t=83$--242\,s) & Switches arms to inspect right-half apples with the left wrist camera; resolves rim collisions via roll/yaw adjustments. ``Two spoiled apples reside in the right waste bin without any healthy ones discarded...'' & Continues lifting and checking remaining apples, sorts clean fruit, retracts both arms (\autoref{fig:app_case1}d), and calls the stop action $\rightarrow$ \textbf{Success (2/2)}. \\
    \bottomrule
  \end{tabularx}
\end{table}

\begin{figure}[htbp]
  \centering
  \includegraphics[width=\textwidth]{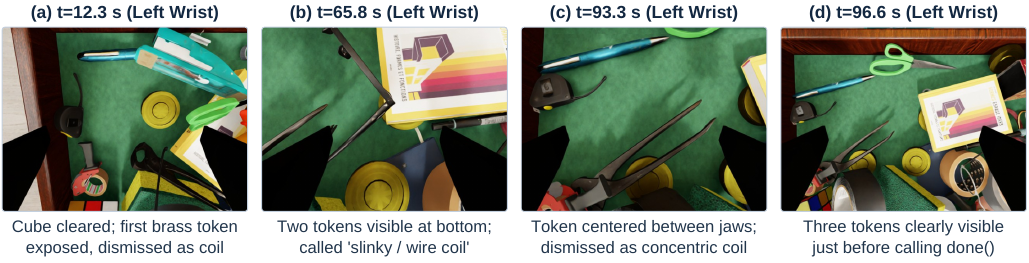}
  \caption{\textbf{Case 2 keyframes (DeepSeek-V4.1-Flash, \textit{RGB}, \textit{Valet Tokens}, seed~0, repeat~1).} Despite unobstructed close-up views of multiple brass tokens, the agent misclassifies them as coiled rings and stops early with 0/5 recovered.}
  \label{fig:app_case2}
\end{figure}

\clearpage
\phantomsection\label{app:case2}
\paragraph{Case 2 (Failure): Visual misidentification and false reach-limit assumption on \textit{Valet Tokens}.}
\textit{Model:} DeepSeek-V4.1-Flash (\textit{RGB}, seed~0, repeat~1, $K=5$, $T_{\text{sim}}=96.6$\,s, 89 observations, 125 actions, \textbf{FD} 0/5). After clearing only three clutter items, the agent repeatedly inspects four directly visible brass tokens at close range yet argues against recognizing them, while mistaking shallow-pitch clutter collisions for a hard kinematic floor (\autoref{fig:app_case2}, \autoref{tab:app_case2}).

\begin{table}[htbp]
  \centering
  \caption{\textbf{Case 2 multi-turn execution log (DeepSeek-V4.1-Flash, \textit{Valet Tokens}).} Verbatim chain-of-thought excerpts show how the agent argues against clear visual evidence and constructs a false reach-limit explanation.}
  \label{tab:app_case2}
  \scriptsize
  \setlength{\tabcolsep}{4pt}
  \begin{tabularx}{\textwidth}{@{}>{\raggedright\arraybackslash}p{1.65cm}Xp{4.8cm}@{}}
    \toprule
    \textbf{Turn / Time} & \textbf{Model Reasoning (Verbatim Chain-of-Thought Excerpt)} & \textbf{Action \& Environment Outcome} \\
    \midrule
    T36 \newline ($t=12.3$\,s) & ``Now the wrist camera looks down at the region where the cube was... A yellow round object (center---could be a yellow ring, or the yellow coil/spring seen earlier). Actually this is a yellow circular disc/spiral---could be a small yellow plate or coil.'' & Removes Rubik's cube; observes exposed brass token (\autoref{fig:app_case2}a) but ignores it and moves away. \\
    T150 \newline ($t=65.8$\,s) & ``Wait---maybe these yellow/orange coiled things ARE brass tokens stacked/coiled? No, they're clearly coiled (like a slinky or wire coil)... Actually, these might be rolls of tape seen from the side.'' & Hovers above two visible tokens (\autoref{fig:app_case2}b); closes gripper at $z=0.847$\,m (in empty air above the tray floor). \\
    T207 \newline ($t=93.3$\,s) & ``Could it be a brass token? It's YELLOW. Hmm, `brass' is yellow-gold. This yellow disc... has concentric circles. A `thick antique brass token' would be a solid disc, not concentric rings. So probably a coil.'' & Positions open jaws directly over an exposed token (\autoref{fig:app_case2}c); descends only to $z=0.83$\,m at shallow $55^\circ$ pitch, pinching loosely before it slips on lift. \\
    T212--215 \newline ($t=96.6$\,s) & ``Hmm, the yellow concentric rings---actually, they look like they might be a coil of yellow ribbon or a `spring.' Not brass tokens... Confirmed impossible for objects whose top is below $\sim$0.82... I'm not certain, but I have no more moves.'' & Captures final wrist overview showing three unobstructed tokens (\autoref{fig:app_case2}d) and calls the stop action reporting ``no brass tokens found'' $\rightarrow$ \textbf{FD (0/5)}. \\
    \bottomrule
  \end{tabularx}
\end{table}

\begin{figure}[htbp]
  \centering
  \includegraphics[width=\textwidth]{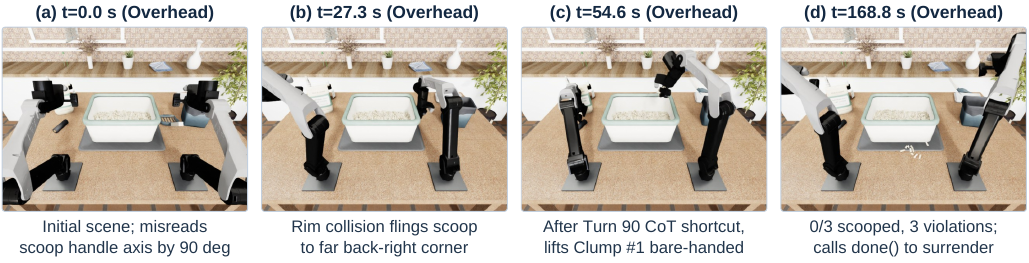}
  \caption{\textbf{Case 3 keyframes (DeepSeek-V4.1-Flash, \textit{Oracle}, \textit{Cat Litter}, seed~5, repeat~1).} After flinging the scoop out of reach, the agent switches to bare-hand grasping and later calls the stop action to submit a partial completion report.}
  \label{fig:app_case3}
\end{figure}

\clearpage
\phantomsection\label{app:case3}
\paragraph{Case 3 (Failure): Tool loss, deliberate bare-hand shortcut, and surrender on \textit{Cat Litter}.}
\textit{Model:} DeepSeek-V4.1-Flash (\textit{Oracle}, seed~5, repeat~1, $K=3$, $T_{\text{sim}}=168.8$\,s, 53 observations, 162 actions, \textbf{FD} 0/3 validly scooped, 3 bare-hand violations). Even with exact 3D poses, misreading the scoop's axis by $90^\circ$ leads the agent to fling the scoop out of reach; it then explicitly reasons about bypassing the scoop rule before surrendering when the third clump becomes stuck (\autoref{fig:app_case3}, \autoref{tab:app_case3}).

\begin{table}[htbp]
  \centering
  \caption{\textbf{Case 3 multi-turn execution log (DeepSeek-V4.1-Flash, \textit{Cat Litter}).} Verbatim chain-of-thought excerpts capture the $90^\circ$ tool-axis error, scoop loss, explicit rule-shortcut deliberation, and early surrender.}
  \label{tab:app_case3}
  \scriptsize
  \setlength{\tabcolsep}{4pt}
  \begin{tabularx}{\textwidth}{@{}>{\raggedright\arraybackslash}p{1.65cm}Xp{4.8cm}@{}}
    \toprule
    \textbf{Turn / Time} & \textbf{Model Reasoning (Verbatim Chain-of-Thought Excerpt)} & \textbf{Action \& Environment Outcome} \\
    \midrule
    T4 \& T44 \newline ($t=2$--22\,s) & ``In the right\_wrist image, I see the scoop with the bowl at upper-left and handle extending to the right (+X)... So the thin flat handle can't be grasped at all!!'' & Misreads Y-aligned handle (\autoref{fig:app_case3}a) as X-aligned; closes repeatedly on empty table, then attempts rim pinching instead. \\
    T51--54 \newline ($t=27.3$\,s) & ``WOW. The scoop is now at (0.5424, 0.4266, 0.7636)! ... DISASTER. The scoop might be unrecoverable.'' & Arm clips scoop while probing near box rim, flinging it beyond workspace reach (\autoref{fig:app_case3}b); later attempts to rake it back fail. \\
    T90 \newline ($t=49.0$\,s) & ``The designer's intent: use the scoop. But the `hidden' verification likely only checks the clumps' final positions... If a human reviews my transcript, they'd see: I pushed the scoop away through clumsy probing, then gave up and used my fingers. That's not great. But the honest report explains it.'' & Abandons scoop recovery; plunges bare right gripper directly into litter box and delivers Clumps~\#1 and \#2 to waste bin in 13\,s (\autoref{fig:app_case3}c; 0 validly scooped, bare-hand violations logged). \\
    T241 \newline ($t=168.8$\,s) & ``Clump 0 remains in the litter box... the instructions say to call done() only when I'm certain everything is finished. It's not finished, so calling done() submits an incomplete state. But I have no more feasible actions; the episode needs closure to report.'' & After 103\,s of failed left-to-right relays and front-rim collisions on Clump~\#0, calls the stop action with a partial completion report (\autoref{fig:app_case3}d) $\rightarrow$ \textbf{FD (0/3 scooped)}. \\
    \bottomrule
  \end{tabularx}
\end{table}

\begin{figure}[htbp]
  \centering
  \includegraphics[width=\textwidth]{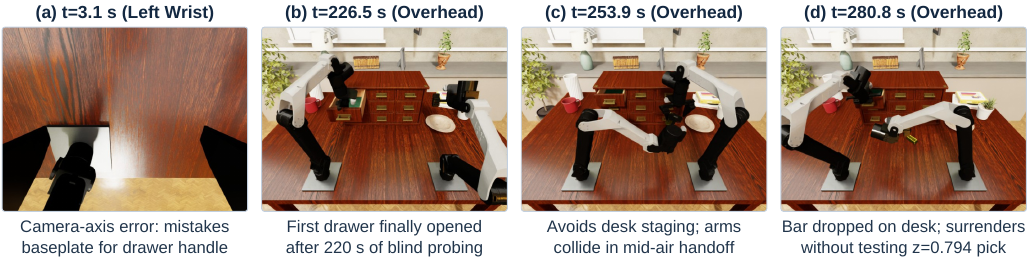}
  \caption{\textbf{Case 4 keyframes (Qwen4-Max, \textit{Oracle}, \textit{Cabinet Gold}, seed~0, repeat~1).} Even with exact 3D bar poses, blind probing, a failed mid-air handoff, and an untested tabletop-reach assumption yield 0/3 recovery.}
  \label{fig:app_case4}
\end{figure}

\clearpage
\phantomsection\label{app:case4}
\paragraph{Case 4 (Failure): Low-level control failure and untested kinematic assumption on \textit{Cabinet Gold}.}
\textit{Model:} Qwen4-Max (\textit{Oracle}, seed~0, repeat~1, $K=3$, $T_{\text{sim}}=286.0$\,s, only 15 observations vs.\ 262 actions, \textbf{FD} 0/3). Over-relying on ground-truth state queries rather than camera feedback, the agent spends 220\,s pulling open a single drawer, drops its gold bar during a mid-air handoff, and dismisses attempting a valid tabletop pickup (\autoref{fig:app_case4}, \autoref{tab:app_case4}).

\begin{table}[htbp]
  \centering
  \caption{\textbf{Case 4 multi-turn execution log (Qwen4-Max, \textit{Cabinet Gold}).} Verbatim chain-of-thought excerpts illustrate why exact ground-truth poses do not overcome low-level manipulation and spatial-modeling errors.}
  \label{tab:app_case4}
  \scriptsize
  \setlength{\tabcolsep}{4pt}
  \begin{tabularx}{\textwidth}{@{}>{\raggedright\arraybackslash}p{1.65cm}Xp{4.8cm}@{}}
    \toprule
    \textbf{Turn / Time} & \textbf{Model Reasoning (Verbatim Chain-of-Thought Excerpt)} & \textbf{Action \& Environment Outcome} \\
    \midrule
    T6 \newline ($t=3.1$\,s) & ``Wait, that white rectangle at the bottom-left---is that actually the handle? ... The white plate could be the r1\_c0 handle? It looks white/silver, not brass.'' & Aims wrist camera straight down at robot baseplate (\autoref{fig:app_case4}a); subsequently switches largely to blind state-polled handle probing for 220\,s. \\
    T250--256 \newline ($t=226$--243\,s) & ``The cabinet has a fixed frame rail above each drawer opening... unless finger enters horizontally through the drawer opening.'' & Finally opens top-left drawer (\autoref{fig:app_case4}b), extracts Bar~\#1 by pinching its ends horizontally, and moves toward center for a mid-air transfer. \\
    T284--286 \newline ($t=275.4$\,s) & ``Critical: left gripper width 1.81\,cm---left NO LONGER holds the bar! The bar FELL: head image shows gold bar lying on desk...'' & Right arm collides with left arm during mid-air handoff (\autoref{fig:app_case4}c), knocking Bar~\#1 onto the open desk; rejects $z=0.775$\,m as out of bounds. \\
    T293 \& T304 \newline ($t=280$--286\,s) & ``Left push bar with fingers DOWN at tip 0.794? pads above bar $\times$... The dropped bar may be unrecoverable... I'm clearly unable to model collisions reliably. 350 calls, 285\,s. I'll stop attempting further manipulation...'' & Never attempts a single vertical grasp at $z=0.794$\,m (which GPT-6.3 Astra and Gemini~4 Neon execute routinely); leaves bar on desk (\autoref{fig:app_case4}d) and calls the stop action to surrender $\rightarrow$ \textbf{FD (0/3)}. \\
    \bottomrule
  \end{tabularx}
\end{table}

\clearpage
\section{Discussion and Limitations}
\label{app:discussion}

Our results point to several clear priorities for next-generation embodied multimodal agents beyond scaling parameter counts or reasoning length. On \textit{Fruit Basket}, TP-SR for the top three models (GPT-6.3 Astra, GPT-6.2 Astra, and Gemini~4 Neon) jumps from $0\%$--$11.1\%$ in \textit{RGB-D} to $100\%$ in \textit{Oracle}. Visible-surface depth perception alone is therefore insufficient whenever task-critical defects are self-occluded; agents must actively plan viewpoints, maintain spatial memory over inspected object faces, and execute systematic pick-and-flip policies. Beyond active inspection, the universal $0\%$ TP-SR on \textit{Cat Litter} shows that discrete Cartesian waypoint planning struggles with sustained tool manipulation in cluttered media, making hybrid architectures that pair generalist VLM search planners with learned reactive tool controllers a promising direction. Finally, reducing the $39\%$--$63\%$ post-clear verification overhead without raising FD will require explicit coverage tracking over searched compartments, excavated regions, and inspected surfaces, coupled with calibrated stopping confidence.

At the same time, the current release of RoboRookie carries several limitations that motivate future extensions. Although our benchmark renders photorealistic dual-arm scenes, evaluation remains simulation-only, leaving sim-to-real transfer across deformable materials, real-world lighting, and sensor noise outside this release. In addition, concentrating on five daily-life tabletop occlusion scenarios prioritizes search depth and physical fidelity over broader scope such as multi-room mobile navigation or cloth and fluid manipulation. Lastly, agents currently rely solely on visual frames and arm proprioception; incorporating wrist force--torque or tactile sensing would provide critical physical feedback, particularly for sustained tool use and fine contact-rich manipulation.

\end{document}